\pdfoutput=1
\documentclass[letterpaper]{article} 
\usepackage{aaai2027}  
\usepackage[hyphens]{url}  
\usepackage{graphicx} 
\usepackage{natbib}  
\usepackage{caption} 
\usepackage{algorithm}
\usepackage{algorithmic}
\usepackage{verbatim}

\usepackage{newfloat}
\usepackage{listings}
\DeclareCaptionStyle{ruled}{labelfont=normalfont,labelsep=colon,strut=off} 
\floatstyle{ruled}
\newfloat{listing}{tb}{lst}{}
\floatname{listing}{Listing}

\usepackage{booktabs}
\usepackage{multirow}
\usepackage{makecell}
\usepackage{placeins}
\usepackage{amsmath}
\usepackage{amssymb}
\usepackage{amsthm}
\newtheorem{proposition}{Proposition}

\title{Measured Intervention Value Depends on the Evaluation Setting: Attribution in Discriminative VLM Hallucination Benchmarks}
\author{
    MinSeong Kang,
    YoungJoon Yoo\corresponding
}
\affiliations{
    Department of Artificial Intelligence, Chung-Ang University, Seoul, Republic of Korea\\
    \{rkdalstjd0413, EMAIL2\}@cau.ac.kr
}

\begin{document}

\maketitle

\begin{abstract}
Inference-time interventions improve VLM accuracy on discriminative
hallucination benchmarks, but an accuracy gain does not show that the
intervention adds sample-specific information about the ground-truth answer.
We measure this information as Residual Intervention Value (RIV): the
held-out log-loss reduction when a label predictor also receives the
intervention response (the change in the Yes--No margin).
Measured RIV depends on three choices: retained baseline information,
source-image grouping, and predictor family.
A compressed baseline creates apparent value even when the response is
fully determined by the baseline state, because the response restores
what was omitted.
Our matched-predictor evaluation declares all three choices, matches
folds, preprocessing, and selection between the two predictors, and
allows selection to return the response-free predictor.
On POPE, XGBoost NLL-RIV ($10^{-3}$) for LLaVA-1.5/VGA falls from $+57.5$
in a compressed, question-level setting to $-0.9$ once the baseline
margin is retained and images are grouped.
PAI, M3ID, and VGA on a 13B backbone show the same drop.
The gap repeats across partitions and is not reproduced by logistic,
spline-logistic, or MLP predictors.
The evaluation does not return zero by construction: on AMBER, three of
four backbone--intervention pairs keep positive NLL-RIV across
alternative references and repeated grouped partitions, including
LLaVA-1.5/VAF, which lowers accuracy.
RIV therefore complements accuracy rather than ranking interventions,
and an attribution claim holds only under the retained baseline
information, transfer unit, and predictor family it declares.
\end{abstract}

\section{Introduction}
\label{sec:introduction}

\begin{figure}[t]
\centering
\includegraphics[width=\columnwidth]{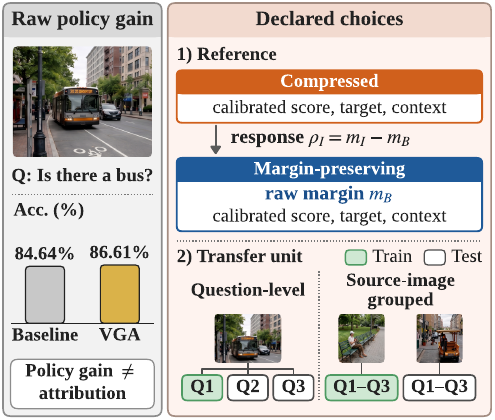}
\caption{Policy gain is not attribution.
Left: an accuracy gain shows that an intervention is useful, not that it
adds sample-specific information.
Right: attribution depends on the declared reference, transfer unit, and
predictor family.}
\label{fig:overview}
\end{figure}

Inference-time interventions improve vision--language model (VLM)
performance without retraining by modifying decoding, attention,
visual-token processing, or output
scores~\citep{zhao2025tell,yin2025clearsight}.
Their accuracy is compared with that of the unmodified baseline on
discriminative benchmarks~\citep{li2023evaluating,wang2023amber}.
An accuracy gain shows that the policy is useful, but not why:
global score shifts or decision boundary changes can improve accuracy
without adding sample-specific information about the answer.
We call the question of whether an intervention adds such information
beyond a declared baseline-side reference \emph{intervention
attribution} (Figure~\ref{fig:overview}).

Accuracy alone cannot separate these explanations.
On Full POPE with LLaVA-1.5, VGA gains $1.97$ percentage points,
yet a response-free predictor using only the
baseline margin, queried target, and target-conditioned calibration
reaches $88.26\%$, above both reported intervention accuracies
(Table~\ref{tab:motivation}).
Global calibration and a target-specific prior account for most
of this gain.

\begin{table}[t]
\centering
{\small
\setlength{\tabcolsep}{5pt}
\begin{tabular}{lcc}
\toprule
Policy or predictor & Accuracy & $\Delta$ \\
\midrule
\multicolumn{3}{l}{\emph{Executed policies}} \\
Baseline                 & 84.64 & -- \\
VGA                      & 86.61 & $+1.97$ \\
VAF$^\dagger$            & 86.47 & $+1.83$ \\
\midrule
\multicolumn{3}{l}{\emph{Response-free diagnostics}} \\
Raw decision             & 84.64 & -- \\
Global calibration       & 86.12 & $+1.48$ \\
\quad + target prior     & 87.46 & $+1.33$ \\
\quad + target intercept & 88.02 & $+0.57$ \\
\quad + target slope     & 88.26 & $+0.23$ \\
Target isotonic          & 86.94 & $-1.31$ \\
\bottomrule
\end{tabular}
}
\caption{Full POPE accuracy with LLaVA-1.5.
Label-fitted response-free diagnostics exceed both reported
intervention accuracies under source-image-grouped out-of-fold
evaluation.
The baseline uses the first-token Yes/No decision; VGA and $^\dagger$VAF
parse generated answers, VAF with its released prompt.
Policy $\Delta$ is relative to the reported baseline (not runner-matched); diagnostic $\Delta$ is relative to the preceding row.
See Appendix A for row definitions.}
\label{tab:motivation}
\end{table}

We measure attribution with \emph{Residual Intervention Value}
(RIV) under a matched-predictor evaluation.
RIV measures the held-out log-loss reduction obtained by adding
the intervention response (the change in the answer margin) to a
label predictor using only baseline-side information.
With Bayes-optimal predictors, this reduction equals the conditional
mutual information between the answer and response given the retained
baseline information.
In finite samples, measured RIV depends on three choices: retained
baseline information, transfer unit, and predictor family.
Each choice changes what a positive value means.

The first choice is the reference.
One candidate reference, a calibrated correctness score, compresses
baseline information into a single probability.
Unlike a new marker in clinical risk prediction, which is measured
separately from existing predictors~\citep{pencina2008evaluating},
the intervention response is defined relative to the baseline margin
and can recover information discarded by compression.
Proposition~\ref{prop:compression} formalizes this
\emph{baseline-compression identification failure}: a response with
no information beyond the full baseline state can appear informative
against a compressed reference.
Our margin-preserving reference retains the raw margin.

The second choice is the transfer unit.
POPE derives multiple questions from each source image, so
question-level cross-validation can place questions from the same
image in both fitting and evaluation folds, allowing a predictor to
exploit shared structure without generalizing to unseen images.
Question-level and source-image-grouped splits thus measure different
forms of generalization.
Clustered inference cannot remove overlap introduced during
preprocessing, selection, or fitting, so source-image grouping must
hold in both the inner and outer
folds~\citep{roberts2017cross,varma2006bias,cawley2010over}.

The third choice is the predictor family.
Under matched conditions, the large attribution gap observed with
a gradient-boosted predictor repeats across partitions but is not
reproduced at the same magnitude by regularized logistic,
spline-logistic, or multilayer perceptron predictors.
Stability within one family does not establish stability across
families.
The predictor family is part of the estimand because it determines
which predictive relationships can be recovered.

We match all remaining fitting and selection conditions between
the two predictors and include the fitted response-free predictor
as a candidate, so selection is never forced to use the response.
Our contributions are as follows:
\begin{itemize}
\item We formalize a baseline-compression identification failure:
a baseline-determined response can show positive RIV against a
compressed reference.

\item We propose a matched-predictor evaluation that declares the
reference, transfer unit, and predictor family, matches remaining
fitting and selection conditions, and admits the response-free
predictor as a candidate.

\item On POPE, XGBoost NLL-RIV ($10^{-3}$) for LLaVA-1.5/VGA falls
from $+57.5$ to $-0.9$ with margin retention and source-image grouping.
PAI, M3ID, and VGA on a 13B backbone show similar attenuation.
At the POPE sample size, the evaluation achieves about $90\%$
power for an oracle RIV of $5$ in the tested simulations.

\item On AMBER, three of four backbone--intervention pairs retain
positive RIV across alternative references and in every repeated
grouped partition under at least three of four predictor families.
These include LLaVA-1.5/VAF, whose accuracy decreases.
Together with POPE, this shows that accuracy and RIV can
diverge in either direction.
\end{itemize}
To summarize, RIV complements accuracy as a diagnostic of attribution rather
than an intervention ranking metric.
\section{Related Work}
\label{sec:related_work}

\paragraph{VLM hallucination mitigation.}
Multimodal hallucination is studied across discriminative and generative
settings~\citep{bai2024hallucination,yin2024survey}.
Mitigation includes training-based
methods~\citep{yu2024rlhf,zhou2024aligning} and training-free
interventions that modify decoding, attention, visual-token processing,
or output scores at inference
time~\citep{zhao2025tell,yin2025clearsight,liu2024paying,huang2024opera,leng2024mitigating,chen2024halc,favero2024multi}.
On discriminative benchmarks, mitigation is commonly evaluated by
policy accuracy~\citep{li2023evaluating,wang2023amber}.
\citet{yang2025understanding} identify hallucination heads through
causal mediation analysis and intervene on them.
LENS highlights the limited diagnostic value of existing hallucination
evaluations~\citep{gu2024lens}.
We instead examine what an intervention response adds about the
answer beyond baseline-side information.

\paragraph{Incremental predictive value.}
Comparing reference and augmented predictors is an established
approach to assessing the predictive contribution of a new variable
in clinical risk
prediction~\citep{pencina2008evaluating,pencina2011extensions,steyerberg2010assessing}.
Critiques of reclassification and discrimination improvement measures
highlight their sensitivity to model specification, estimation, and
calibration, including apparent gains from uninformative
variables~\citep{pepe2015net,hilden2014note,kerr2014net,leening2014net}.
Unlike separately measured clinical markers, intervention responses
are defined relative to the baseline margin and can recover information
discarded by a compressed reference.
This can produce the baseline-compression identification failure
studied here.
We use calibration to construct response-free
references~\citep{platt1999probabilistic,zadrozny2002transforming,guo2017calibration},
not as a replacement for the deployed intervention.

\paragraph{Grouped generalization.}
When observations share a source, sample-level and source-grouped
cross-validation assess different forms of
generalization~\citep{roberts2017cross,varoquaux2017assessing}.
Clustered inference on held-out losses adjusts uncertainty rather
than changing the transfer unit~\citep{field2007bootstrapping,bates2023cross}.
Selection and preprocessing are themselves fitting operations, so
source-image grouping must hold at both levels of nested
evaluation~\citep{varma2006bias,cawley2010over}.
POPE inherits this structure through per-image question sets,
so the transfer unit is part of the estimand.
\section{Matched-Predictor Evaluation}
\label{sec:method}

\subsection{Problem Setup}

For a discriminative benchmark item $x$, let $Y \in \{0,1\}$ denote the
ground-truth Yes--No answer, and let $m_B(x)$ and $m_I(x)$ denote the
baseline and intervened Yes--No margins produced by the VLM.
The intervention response is
\begin{equation}
\rho_I(x) = m_I(x) - m_B(x).
\label{eq:response}
\end{equation}
For margin-based decisions, an intervention changes accuracy only
through the output margin, so we measure attribution at this output
level; information in hidden states that does not reach the margin is
outside the estimand.

Given a response-free representation $Z(x)$, we compare two predictors of
$Y$:
\begin{equation}
q_0(x) = f_0\!\left(Z(x)\right), \qquad
q_1(x) = f_1\!\left(Z(x), \rho_I(x)\right),
\label{eq:predictors}
\end{equation}
and define the Residual Intervention Value of $\rho_I$ under a utility
$U$ oriented so that larger is better:
\begin{equation}
\begin{aligned}
\mathrm{RIV}(U) &= U(q_1) - U(q_0),\\
\mathrm{RIV}_{\mathrm{NLL}} &= \mathcal{L}(q_0) - \mathcal{L}(q_1),
\end{aligned}
\label{eq:riv}
\end{equation}
where $\mathcal{L}$ is the negative log-likelihood (NLL), the primary
outcome and inner-fold selection objective; the Brier
score~\citep{glenn1950verification} is a secondary proper
score~\citep{gneiting2007strictly}, with accuracy and AUROC as
threshold and ranking metrics.

\subsection{Why the Reference Matters}

\begin{proposition}[Baseline-compression identification failure]
\label{prop:compression}
There exist joint distributions of $(Y,Z)$, a non-injective $g$, and a
deterministic $r$ such that, for $S = g(Z)$ and $\rho = r(Z)$,
\begin{equation}
I(Y;\rho \mid Z) = 0
\quad\text{but}\quad
I(Y;\rho \mid S) > 0 .
\end{equation}
Moreover, under Bayes-optimal log-loss prediction,
\begin{equation}
\begin{aligned}
L^\star(S) - L^\star(S,\rho) &= I(Y;\rho \mid S),\\
L^\star(Z) - L^\star(Z,\rho) &= 0 .
\end{aligned}
\end{equation}
\end{proposition}

As a minimal witness, take the baseline margin
$m_B \sim \mathrm{Unif}\{-2,-1,1,2\}$, the label
$Y = \mathbf{1}\{|m_B| = 2\}$, $Z = m_B$, $S = \mathrm{sign}(m_B)$, and
$m_I = 2m_B$, so that $\rho = m_B$.
Conditioned on $S$, the two compatible values of $m_B$ are equally likely
and carry opposite labels, so $S$ alone yields $50\%$ Bayes accuracy,
whereas $(S,\rho)$ determines $Y$ exactly.
The proof and a Brier-risk analogue are given in Appendix~B.

Proposition~\ref{prop:compression} is an existence statement, not a
causal account of any empirical estimate: positive value relative to a
compressed reference is insufficient evidence of information beyond a
richer baseline state.
It motivates retaining $m_B$ in the reference, with compressed references as controls.

\subsection{Declared Reference and Matched Predictors}

Following Proposition~\ref{prop:compression}, our primary POPE
reference retains the baseline margin alongside calibrated and
contextual baseline-side information:
\begin{equation}
Z_{\mathrm{pri}} = \bigl(m_B,\, s_{\mathrm{iso}},\,
\mathrm{onehot}(T),\, c_{\mathrm{CLIP}}\bigr),
\label{eq:reference}
\end{equation}
where $T$ is the queried target, $s_{\mathrm{iso}}$ is the logit of a
target-specific isotonic reliability score $q_{\mathrm{iso}}$ clipped to
$[\epsilon, 1-\epsilon]$ with $\epsilon =
10^{-5}$~\citep{zadrozny2002transforming}, and $c_{\mathrm{CLIP}}$ is an
external image--target compatibility score computed with
CLIP~\citep{radford2021learning}.
Writing $F_0$ for the components of $Z_{\mathrm{pri}}$ as a feature set,
the response-aware predictor receives
\begin{equation}
F_1 = F_0 \cup \bigl\{\rho_I,\;
\rho_I \cdot s_{\mathrm{iso}},\;
\rho_I \cdot c_{\mathrm{CLIP}}\bigr\}.
\label{eq:features}
\end{equation}
The interaction terms let additive predictors (logistic and
spline-logistic) capture context-dependent response effects.

Retaining $m_B$ makes the raw margin directly available to both
predictors.
We include $c_{\mathrm{CLIP}}$ because image--target compatibility is
available without running the intervention.
Because CLIP is external to the evaluated VLM, we also evaluate a
CLIP-free reference and a baseline-only reference that retains the
margin, the target, and a global isotonic score.
Beyond the declared reference, $q_0$ and $q_1$ share the predictor
family, fold assignments, preprocessing, hyperparameter search space, and
inner-fold selection objective, so that the measured difference is
attributable to the availability of $\rho_I$ and not to any other
modeling choice.

\subsection{Grouped Nested Cross-Fitting}

The primary transfer unit for POPE is the unseen source image.
Let $G_i$ denote the source-image identifier of item $i$.
For each outer fold $k$ we require
\begin{equation}
\{G_i : i \in \mathcal{D}^{(k)}_{\mathrm{tr}}\} \cap
\{G_i : i \in \mathcal{D}^{(k)}_{\mathrm{te}}\} = \emptyset ,
\label{eq:grouping}
\end{equation}
and enforce the same condition on the inner folds constructed within
each outer-training partition.
We use five grouped outer folds and four grouped inner folds.
For each outer fold: all supervised preprocessing, including the
target-specific isotonic mapping, is fitted separately within each
inner-training partition; candidate configurations for $q_0$ and $q_1$
are scored on the corresponding inner-validation partitions; selection is
by aggregated inner-fold NLL; the selected preprocessing and predictor
are refitted on the full outer-training partition; and evaluation is
performed on the source-image-disjoint outer-test partition.

Enforcing Equation~\ref{eq:grouping} only in the outer loop would be
insufficient.
Question-level inner splits allow source images to recur across
inner-training and inner-validation partitions, so preprocessing
and selection can favor configurations that exploit image-shared
structure unavailable on unseen outer-test
images~\citep{varma2006bias,cawley2010over}.
Clustered inference on held-out losses cannot undo this, because it
adjusts the uncertainty of an estimate rather than the information used
to produce it.

\subsection{Identity-Inclusive Selection}

Restricting selection to response-using candidates would force $q_1$
to use $\rho_I$ even when it offers no predictive benefit.
The candidate set for $q_1$ therefore includes the fitted $q_0$ as an
identity option.
If every response-using configuration has worse aggregated inner-fold
NLL, the identity candidate is selected and that fold contributes exactly
zero to RIV.
Identity selection uses inner folds and does not guarantee non-negative
outer-fold RIV.
We report the number of folds selecting identity alongside every RIV
estimate.

\subsection{Clustered Inference}

Let $d_i = \ell_{\mathrm{NLL}}(y_i, q_{0,i}) -
\ell_{\mathrm{NLL}}(y_i, q_{1,i})$ denote the paired sample-level
improvement, so that $\widehat{\mathrm{RIV}} = n^{-1}\sum_i d_i$.
Confidence intervals resample source-image identifiers with
replacement~\citep{efron1992bootstrap,field2007bootstrapping}, retaining
all questions of a sampled image together, and use $2{,}000$ paired
replicates.
The same sampled clusters are used for $q_0$, $q_1$, and every
specification contrast within a replicate, preserving the paired
dependence structure.
Target-clustered intervals, obtained by resampling queried object
categories, are reported as a sensitivity analysis.

These \emph{conditional} intervals hold the cross-fitted predictions
fixed, without repeating preprocessing, selection, or fitting.
They quantify uncertainty over held-out source images rather than over
the full pipeline.
We therefore repeat the entire procedure over ten seed-matched partitions
and validate the full pipeline under an exact null.

\subsection{Specification Grid}

\begin{table}[t]
\centering
{\small
\setlength{\tabcolsep}{4pt}
\begin{tabular}{clll}
\toprule
 & Reference & Split & Test images \\
\midrule
A & Compressed ($Z_{\mathrm{pri}} \setminus m_B$) & Question & may recur \\
B & Margin-preserving ($Z_{\mathrm{pri}}$)        & Question & may recur \\
C & Compressed ($Z_{\mathrm{pri}} \setminus m_B$) & Image    & unseen \\
D & Margin-preserving ($Z_{\mathrm{pri}}$)        & Image    & unseen \\
\bottomrule
\end{tabular}
}
\caption{Specification grid and the estimand of each condition.
Positive RIV is held-out predictive value beyond the reference, within a
declared predictor family; under question-level splitting, test images
may also appear in fitting folds.
$Z_{\mathrm{pri}}$ is defined in Equation~\ref{eq:reference}.
D is the primary specification.}
\label{tab:grid}
\end{table}
We vary two of the three declared choices while holding the remaining
procedure fixed (Table~\ref{tab:grid}); the third, predictor family, is
varied separately in the predictor-family analysis below.
Writing $\widehat{R}_A, \dots, \widehat{R}_D$ for the corresponding
estimates, reference sensitivity is measured by
$\widehat{R}_A - \widehat{R}_B$ under question-level splitting and
$\widehat{R}_C - \widehat{R}_D$ under grouping; split sensitivity by
$\widehat{R}_A - \widehat{R}_C$ and $\widehat{R}_B - \widehat{R}_D$; and
their interaction by
$(\widehat{R}_A - \widehat{R}_B) - (\widehat{R}_C - \widehat{R}_D)$.
All contrasts are computed within common image-cluster bootstrap
replicates.
Because the two axes can interact, we read the grid as a sensitivity
study and not as an additive decomposition: the A--B and A--C changes
need not sum to the A--D change.
Positive RIV indicates held-out predictive gain, not causal grounding.

\subsection{Finite-Sample Diagnostic Design}

Because our primary estimates are small, we characterize what the
procedure can resolve before interpreting them.

\paragraph{Exact conditional null.}
We generate grouped data from a latent-Gaussian process whose response
innovations are independent of the labels given $Z$, so that
$Y \perp \rho^{(0)} \mid Z$ holds by construction
(Appendix~L.2).
At $n = 4{,}500$ ($250$ source images, $300$ replicates), we run this
null twice: once with a fixed response-aware predictor, and once
rerunning the complete pipeline (grouped nested splitting, foldwise
preprocessing, hyperparameter and identity selection, outer refitting,
and clustered inference) in every replicate; the second version tests
whether nested selection itself induces spurious positive RIV.
A replicate rejects the null when the one-sided 95\%
image-clustered bootstrap lower bound, defined as the 5th
percentile of the bootstrap RIV distribution, exceeds zero.

\paragraph{Power.}
Starting from the same $\rho^{(0)}$, we inject a label-aligned channel,
either linear, $\rho^{(0)} + \alpha(2Y-1)$, or context-dependent,
$\rho^{(0)} + \alpha h(Z)(2Y-1)$ with $h$ fixed before simulation, at
oracle NLL-RIV ($10^{-3}$) of $2.5$ and $5$, and rerun the full pipeline
at the POPE sample size ($n = 9{,}000$, $100$ replicates per cell); Appendix~L.4 adds a finer grid at $n = 4{,}500$.
These probes assess resolution, not intervention mechanisms.

\paragraph{Real-covariate stress tests.}
We retain the observed labels, reference features, source-image groups,
and group-size structure, and replace only $\rho_I$ with a controlled
synthetic response drawn from three noise families and five baseline- or
target-derived families.
Because the real benchmark may carry contextual structure not captured by
the declared covariates, these are false-attribution stress tests rather than tests of Type-I error under an exact conditional null.
\section{Experiments}
\label{sec:experiments}

\subsection{Experimental Setup}
We evaluate primarily on Full POPE~\citep{li2023evaluating},
with $9{,}000$ binary object-presence questions over $500$ source
images from the random, popular, and adversarial subsets.
We evaluate VGA~\citep{zhao2025tell} and VAF~\citep{yin2025clearsight}
on LLaVA-1.5-7B~\citep{liu2024improved},
LLaVA-NeXT-8B~\citep{liu2024llavanext}, and
Qwen2.5-VL-7B~\citep{bai2025qwen25vltechnicalreport}.
To cover additional mechanisms and model scale, we include
PAI~\citep{liu2024paying}, M3ID~\citep{favero2024multi}, and
VCD~\citep{leng2024mitigating} on LLaVA-1.5-7B and VGA on
LLaVA-1.5-13B.
For each pair, baseline and intervened Yes--No margins come
from the same runner, with responses defined by
Equation~\ref{eq:response}.
Our primary specification (Condition~D, Table~\ref{tab:grid})
uses $Z_{\mathrm{pri}}$ with five image-grouped outer folds
and four grouped inner folds.
We use identity-inclusive XGBoost~\citep{chen2016xgboost}
with inner-fold NLL selection and $2{,}000$ paired
source-image-cluster bootstrap replicates.
NLL-RIV is primary and Brier-RIV secondary.

We illustrate specification sensitivity using LLaVA-1.5/VGA.
NLL-RIV and Brier-RIV are in $10^{-3}$,
accuracy-RIV in percentage points, and absolute NLLs in nats.

\paragraph{Implementation.}
We run VGA, PAI, VCD, and LLaVA-1.5/VAF from official code with released
settings, port VAF to NeXT/Qwen, and implement M3ID. Commits,
hyperparameters, checkpoints, and versions are in Appendix~F.

\subsection{The Reference and the Transfer Unit}
\label{sec:pope_specification}

Margin retention halves the large Condition-A estimate, and image
grouping brings it close to zero (Table~\ref{tab:pope_specification}).
For LLaVA-1.5/VGA, NLL-RIV decreases from $+57.46$ under compressed,
question-level Condition~A to $-0.90$ under Condition~D
($95\%$ CI $[-4.26,+2.40]$), and accuracy-RIV from $+3.40$ to $+0.21$
percentage points.
Grouping produces large $A-C$ and $B-D$ contrasts; retaining the raw
margin matters substantially under question-level splitting ($A-B$) but
its effect is small and unresolved once images are grouped ($C-D$).
The positive interaction shows that the two changes are not additive:
most of the reduction from retaining the margin at question level overlaps with that from grouping.

Across ten seed-matched partitions, mean NLL-RIV is $+49.34\pm6.42$
under~A and $+1.75\pm1.54$ under~D, with A exceeding D in all ten runs
(paired mean difference $+47.59\pm6.61$).
Mean accuracy-RIV falls from $+3.14$ percentage points to $-0.003$, and
the identity candidate is selected in $0/50$ Condition-A folds against
$8/50$ Condition-D folds.
The pattern replicates on LLaVA-NeXT/VGA, where NLL-RIV decreases from
$+24.71$ ($[+20.44,+29.13]$) under~A to $+0.65$ ($[-0.41,+1.71]$)
under~D.

\begin{table*}[t]
\centering
{\small
\begin{tabular*}{0.88\textwidth}{@{\extracolsep{\fill}}clrrrr@{}}
\toprule
Cond. & Specification & NLL-RIV & Image-clustered 95\% CI
      & Brier-RIV & Acc.\ RIV \\
\midrule
A & Compressed / question        & $+57.46$ & $[+49.18,+65.85]$ & $+21.18$ & $+3.40$ \\
B & Margin-preserving / question & $+25.67$ & $[+19.58,+31.93]$ & $+9.46$  & $+1.44$ \\
C & Compressed / image           & $+0.32$  & $[-3.89,+4.41]$   & $-0.32$  & $+0.14$ \\
D & Margin-preserving / image    & $-0.90$  & $[-4.26,+2.40]$   & $-0.17$  & $+0.21$ \\
\bottomrule
\end{tabular*}
}
\caption{Margin retention and image grouping remove the large
Condition-A value (POPE, LLaVA-1.5/VGA).
Proper-score RIV is in units of $10^{-3}$; accuracy RIV is in percentage
points. Paired contrasts with image-clustered intervals are in Appendix~H.2.}
\label{tab:pope_specification}
\end{table*}

\subsection{Reference Sensitivity}
\label{sec:reference_sensitivity}

\begin{figure}[t]
\centering
\includegraphics[width=\columnwidth]{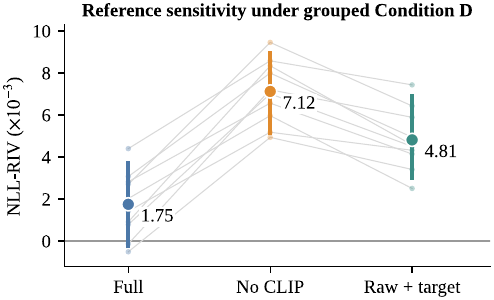}
\caption{Both reduced references raise grouped Condition-D RIV over ten
matched LLaVA-1.5/VGA partitions, varying only the response-free
reference. Faint lines are matched partition-level estimates; markers
are means; bars span the empirical 5th--95th percentiles.}
\label{fig:reference_sensitivity}
\end{figure}

Weakening the reference raises the measured value, but not to the
Condition-A level.
Figure~\ref{fig:reference_sensitivity} varies only the response-free
reference, holding the grouped Condition-D protocol, search space,
selection rule, and fold assignments fixed.
Across the same ten partitions, mean NLL-RIV rises from $+1.75$ under
the full reference to $+7.12$ without CLIP and $+4.81$ under a
raw-margin-plus-target reference; both reduced references exceed the
full reference in all ten paired comparisons, with mean differences of
$+5.37$ and $+3.07$.
A baseline-only reference that adds a global isotonic score to the
margin and target gives $+2.90$ ($[-1.82,+7.76]$) on one grouped
partition.
All three remain below a sixth of the Condition-A mean of $+49.34$.
The raw-margin-plus-target variant also removes the target-specific
isotonic feature, so its increase cannot be attributed to CLIP removal
alone; weakening the response-free predictor raises the measured value
of the response, so the control set is part of the estimand.

\subsection{Predictor-Family Sensitivity}
\label{sec:predictor_sensitivity}

Family sensitivity is concentrated in the compressed, question-level
setting (Table~\ref{tab:predictor_family}).
We repeat Conditions~A and~D over the same ten partitions with
regularized logistic regression, spline-logistic regression, a small MLP,
and XGBoost; within each family, $q_0$ and $q_1$ share folds,
preprocessing, tuning, and the selection objective, and $q_1$ receives
the response features of Equation~\ref{eq:features}.
Across families, Condition~A spans $+0.32$ to $+49.34$, whereas
Condition~D spans $-0.32$ to $+4.18$.
Only XGBoost produces a Condition-A estimate near $50$ or a large $A-D$
contrast; logistic and spline-logistic yield small positive values with
D exceeding A, and the MLP is near zero throughout.
A larger XGBoost search over $24$ configurations (depth
$\{1,2,3,4,6,10\}$, learning rate $\{.01,.03,.05,.1\}$) preserves the
large contrast ($A-D = +48.46$, A exceeding D in all ten partitions)
and lowers Condition~D from $+1.75$ to $+0.58$.

The large XGBoost Condition-A estimate does not come from a weak
response-free predictor: its $q_0$ log-loss is the lowest of the four
families, at $0.225$, and the response-aware predictor lowers it to
$0.176$, which no other family reproduces (losses are compared only
within a condition).
RIV therefore measures response value accessible to a declared predictor
family, and agreement across partitions within one family does not
establish agreement across families.

\begin{table}[t]
\centering
{\small
\setlength{\tabcolsep}{5pt}
\begin{tabular}{lrrr}
\toprule
Predictor & Cond.\ A & Cond.\ D & $A-D$ \\
\midrule
Logistic        & $+0.44\,(0.45)$  & $+2.08\,(0.55)$ & $-1.64$ \\
Spline-logistic & $+2.33\,(0.51)$  & $+4.18\,(0.67)$ & $-1.85$ \\
MLP             & $+0.32\,(1.05)$  & $-0.32\,(1.68)$ & $+0.63$ \\
XGBoost         & $+49.34\,(6.42)$ & $+1.75\,(1.54)$ & $\mathbf{+47.59}$ \\
\bottomrule
\end{tabular}
}
\caption{Only XGBoost produces a large Condition-A value
(LLaVA-1.5/VGA, ten matched partitions, units of $10^{-3}$).
Mean NLL-RIV with seed-level SD in parentheses. Absolute $q_0$ and $q_1$
losses are in Appendix~H.7.}
\label{tab:predictor_family}
\end{table}

\subsection{Results under the Primary Specification}
\label{sec:pope_primary}

No primary-specification estimate on POPE is distinguishable from zero.
Across all six backbone--intervention pairs, NLL-RIV ranges from $-0.97$
to $+0.65$, at most $0.35\%$ of $\mathcal{L}(q_0)$, and every source-image-clustered
conditional interval includes zero (Table~\ref{tab:primary_pope}).
Brier and accuracy estimates are likewise small and sign-variable.
The identity candidate is selected in $14$ of $30$ outer folds, and
among the $16$ response-aware selections a mean inner-fold gain of
$+1.55$ becomes a mean outer-fold RIV of $-0.40$, so inner-fold
improvements at this scale do not transfer.

\begin{table}[t]
\centering
{\small
\setlength{\tabcolsep}{1.5pt}
\begin{tabular}{lrrrcrr}
\toprule
Setting & \makecell{NLL\\$q_0$} & \makecell{NLL\\$q_1$} & RIV & 95\% CI & \% & Id. \\
\midrule
LLaVA-1.5/VGA & $.2818$ & $.2827$ & $-0.90$ & $[-4.3,+2.4]$ & $-0.32$ & $0/5$ \\
LLaVA-1.5/VAF & $.2820$ & $.2829$ & $-0.97$ & $[-2.3,+0.3]$ & $-0.35$ & $3/5$ \\
NeXT/VGA      & $.2250$ & $.2244$ & $+0.65$ & $[-0.4,+1.7]$ & $+0.29$ & $4/5$ \\
NeXT/VAF      & $.2291$ & $.2288$ & $+0.26$ & $[-1.9,+2.6]$ & $+0.11$ & $1/5$ \\
Qwen/VGA      & $.2331$ & $.2334$ & $-0.31$ & $[-1.4,+0.8]$ & $-0.13$ & $4/5$ \\
Qwen/VAF      & $.2386$ & $.2386$ & $-0.01$ & $[-2.0,+2.2]$ & $-0.01$ & $2/5$ \\
\bottomrule
\end{tabular}
}
\caption{No primary POPE estimate resolves from zero (Condition~D).
NLL-RIV is in units of $10^{-3}$; NLLs are in nats, against
$\ln 2 = 0.693$ for a constant predictor; \% is RIV as a share of
$\mathcal{L}(q_0)$. Intervals are image-clustered and conditional on the
cross-fitted predictions. Id.\ is the number of outer folds selecting
the identity candidate. Brier and accuracy results are in Appendix~I.}
\label{tab:primary_pope}
\end{table}

\subsection{Other Interventions and Scale}
\label{sec:breadth}

The attenuation recurs across intervention mechanisms and model scale
(Table~\ref{tab:breadth}).
PAI falls from $+32.00$ under Condition~A to $-0.46$ under Condition~D,
M3ID from $+44.67$ to $+0.20$, and VGA on LLaVA-1.5-13B from $+39.64$ to
$-0.57$, and every Condition-D interval includes zero.
VGA on the 13B backbone raises margin-sign accuracy by $3.1$ percentage
points while its Condition-D RIV is negative, a second case in which an
accuracy gain carries no measured item-specific value.
For VCD, whose intervened margin is its contrastive Yes--No margin
before the plausibility cutoff, RIV is zero
under Condition~A, where the identity candidate is selected in every
fold, and near zero under Condition~D.

\begin{table}[t]
\centering
{\small
\setlength{\tabcolsep}{3pt}
\begin{tabular}{lrrrcr}
\toprule
Intervention & $\Delta$Acc & Cond.\ A & Cond.\ D & D 95\% CI & Id. \\
\midrule
PAI       & $-0.49$ & $+32.00$ & $-0.46$ & $[-1.90,+1.02]$ & $4/5$ \\
M3ID      & $+0.36$ & $+44.67$ & $+0.20$ & $[-2.82,+3.11]$ & $1/5$ \\
VCD       & $+0.06$ & $0.00$   & $-0.03$ & $[-1.19,+1.17]$ & $2/5$ \\
VGA (13B) & $+3.10$ & $+39.64$ & $-0.57$ & $[-2.83,+1.71]$ & $3/5$ \\
\bottomrule
\end{tabular}
}
\caption{Condition-D RIV is near zero across further interventions
and a larger backbone (POPE, LLaVA-1.5-7B unless noted).
$\Delta$Acc is the change in margin-sign accuracy against the
same-runner baseline, in percentage points; NLL-RIV is in units of
$10^{-3}$; Id.\ counts Condition-D identity folds. Implementation details are in Appendix~F.}
\label{tab:breadth}
\end{table}

\subsection{What the Procedure Can Resolve}
\label{sec:diagnostics}

Under the exact null, the fixed-predictor procedure rejects in $2/300$
replicates ($0.67\%$; $\mathrm{MCSE}=0.47\%$) with mean NLL-RIV $-1.21$.
The complete pipeline yields no rejection in $300$ runs, mean NLL-RIV
$-0.19$, and identity selection in $90.33\%$ of outer folds; zero
observed rejections remain consistent with a small nonzero rate.

At the POPE sample size, the full pipeline detects an oracle NLL-RIV of
$5$ but not reliably one of $2.5$.
An injected response of $5$ is detected in $92\%$ (context-dependent)
and $87\%$ (linear) of $100$ replicates, with identity selected in under
$4\%$ of folds.
At $2.5$, power falls to $37\%$ and $35\%$, and identity is selected in
about $28\%$ of folds.
Estimates are attenuated toward zero, averaging about $3.7$ at an oracle
value of $5$ and $1.1$ at $2.5$; a finer grid at $n=4{,}500$ is in Appendix~L.4.
The procedure therefore separates the Condition-A estimate near $57$
from zero and would usually detect an oracle RIV of $5$ under the tested
alternatives.
The primary estimates have conditional upper bounds of at most
$+2.56$, but these do not establish the absence of predictive value.

The real-covariate stress tests (Table~\ref{tab:diagnostics}) separate
noise from baseline-derived signal.
All three noise families remain small and negative under both
conditions, whereas all five baseline- or target-derived families yield
positive apparent value under compressed Condition~A and negative mean
value under Condition~D.
This pattern is consistent with Proposition~\ref{prop:compression}
and distinguishes baseline-derived value from a generic tendency of the
estimator to reward any added variable.
These tests use fixed predictors and establish sufficiency, not that
compression uniquely explains the POPE attenuation.

\begin{table}[t]
\centering
{\small
\setlength{\tabcolsep}{5pt}
\begin{tabular}{lrr}
\toprule
Synthetic response family & Cond.\ A & Cond.\ D \\
\midrule
IID noise                    & $-1.86$ & $-0.09$ \\
Heteroskedastic noise        & $-2.09$ & $-0.11$ \\
Image-correlated noise       & $-1.59$ & $-0.14$ \\
\addlinespace
Baseline affine              & $+5.92$ & $-0.52$ \\
Baseline-only nonlinear      & $+6.40$ & $-0.97$ \\
Target affine                & $+4.76$ & $-0.54$ \\
Target-conditioned transform & $+1.44$ & $-1.49$ \\
Target spline                & $+2.97$ & $-0.93$ \\
\bottomrule
\end{tabular}
}
\caption{Baseline-derived responses, but not noise, gain apparent value
under the compressed reference. Real-covariate stress tests, mean
NLL-RIV over 20 replicates with fixed predictors, in units of
$10^{-3}$.}
\label{tab:diagnostics}
\end{table}

\subsection{AMBER: Positive Value under the Same Protocol}
\label{sec:amber}

Under grouped Condition~D, three of the four AMBER~\citep{wang2023amber}
pairs we ran (LLaVA-NeXT was not evaluated on AMBER) retain positive
NLL-RIV between $+15.20$ and $+45.84$ (Table~\ref{tab:amber_results}),
$5.5$--$12.2\%$ of $\mathcal{L}(q_0)$ and one to two orders of magnitude above
the POPE estimates, with conditional intervals excluding zero.
The three pairs retain positive RIV with conditional intervals
excluding zero under the full, CLIP-free, and baseline-only references;
on one grouped partition, LLaVA-1.5/VGA gives $+31.73$, $+41.18$, and
$+37.72$.
Across ten grouped partitions, both LLaVA-1.5 pairs are positive in every
partition under all four predictor families, with family means from
$+31.13$ to $+47.05$, and Qwen/VAF under three families (MLP: $6/10$).

The direction of the specification change also differs from POPE.
For LLaVA-1.5/VGA, grouping \emph{raises} the estimate from $+17.54$ to
$+31.75$; for LLaVA-1.5/VAF it rises from $+40.38$ to $+45.84$.
Grouping is a change of estimand, not a correction that can only shrink
estimates.
The difference is visible before fitting the RIV label predictors:
fitting $\rho_I$ on the same
reference out-of-fold and projecting the residual on the label gives
standardized alignments below $0.05$ for all six POPE pairs against
$0.14$--$0.21$ in magnitude for the three AMBER pairs with positive
RIV; the diagnostic, its signs, and its limits are reported in
Appendix~N.4.

\begin{figure}[t]
\centering
\includegraphics[width=\columnwidth]{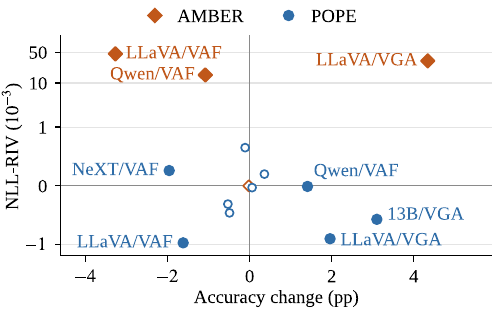}
\caption{Accuracy change does not predict RIV (Condition~D, same-runner
baselines). Open markers move first-token accuracy by less than 1~pp;
the y-axis is linear within $\pm 1$ and logarithmic beyond.}
\label{fig:acc_riv}
\end{figure}

Qwen/VGA selects the identity candidate in all five primary outer folds
and returns exactly zero; across ten partitions, its family means lie
between $-0.17$ and $+0.53$, with at most one positive partition per
family and identity chosen in $50$--$98\%$ of folds.
Finally, positive response value coexists with lower policy accuracy for
LLaVA-1.5/VAF ($-3.27$ percentage points in first-token accuracy) and
Qwen/VAF, whereas on POPE VGA raises accuracy by $1.97$ points with RIV
$-0.90$ (Table~\ref{tab:motivation}): accuracy and RIV can disagree in both directions
(Figure~\ref{fig:acc_riv} shows all fourteen pairs).

\begin{table}[t]
\centering
{\small
\setlength{\tabcolsep}{3pt}
\begin{tabular}{lrcrrr}
\toprule
Setting & RIV & 95\% CI & \makecell{NLL\\$q_0$} & \makecell{NLL\\$q_1$} & \% \\
\midrule
LLaVA-1.5/VGA & $+31.75$ & $[+27.6,+35.9]$ & $.3745$ & $.3428$ & $8.5$ \\
LLaVA-1.5/VAF & $+45.84$ & $[+40.1,+51.2]$ & $.3745$ & $.3287$ & $12.2$ \\
Qwen/VGA      & $0.00$   & $[0,0]$         & $.2661$ & $.2661$ & $0.0$ \\
Qwen/VAF      & $+15.20$ & $[+11.8,+18.7]$ & $.2788$ & $.2636$ & $5.5$ \\
\bottomrule
\end{tabular}
}
\caption{AMBER retains positive value under the primary grouped
Condition~D. NLL-RIV in units of $10^{-3}$ with image-clustered
conditional intervals; NLLs are in nats, against $0.639$ for a constant
predictor; \% is RIV as a share of $\mathcal{L}(q_0)$. Condition-A estimates are in Appendix~N.1.}
\label{tab:amber_results}
\end{table}
\section{Discussion}
\label{sec:discussion}

The three sensitivities have a single implication: the question ``does
this intervention add information?'' is not well posed until a
reference, a transfer unit, and a predictor family have been fixed.
Proposition~\ref{prop:compression} shows that a reference discarding the
baseline margin can credit reconstruction alone, but it does not single
out one admissible reference: among margin-preserving references, the
grouped POPE estimate ranges from $+1.75$ to $+7.12$; question-level and
grouped splitting answer different generalization questions; and only
one of four predictor families produces a large contrast.
None of these answers is wrong, but reporting one without the setting
that produced it is.
We therefore suggest that attribution claims retain the baseline
margin, group folds by source image, and report both a flexible and an
additive predictor family; claims of negligible value require evidence
across all reported families, whereas a reliably positive grouped
held-out RIV under any declared family supports presence.

RIV complements accuracy rather than ranking interventions.
The policy gains of the evaluated interventions are not in question:
a response can shift the decision boundary usefully while carrying no
sample-specific information beyond the baseline state, yet a compressed
reference can assign it positive RIV.
The separation matters most where the two quantities diverge in sign
(Figure~\ref{fig:acc_riv}). AMBER VAF responses are anti-aligned with
the label, consistent with lower accuracy alongside positive RIV, while
POPE accuracy gains of up to $3.1$ points carry RIV indistinguishable
from zero.

Several limits remain. Our analysis is restricted to output margins and
declared reference features, so information only in internal
representations falls outside its scope, and beam-search methods such as
OPERA~\citep{huang2024opera} need another response definition. Our benchmarks are
discriminative, and grouping depends on POPE and AMBER deriving several
items per source image; other benchmarks need their own transfer-unit
analysis. 
Extending RIV to open-ended generation remains future work.
Finally, our resolution analysis constrains only what the tested
procedure can detect at POPE scale.
\section{Conclusion}
\label{sec:conclusion}

Benchmark improvement establishes that an inference-time intervention is
useful, not that its output is informative about individual
predictions.
Measuring the latter depends on three declared choices (the retained
baseline information, the transfer unit, and the predictor family), and
compressing the baseline can create value through reconstruction alone.
Across the same specification grid, POPE and AMBER differ in both the
magnitude and the direction of the grouping effect.
Incremental-value claims should report all three choices and
distinguish results stable within a setting from those stable across
settings; our large POPE contrast is family-specific.
\bibliography{references}

\begin{thebibliography}{39}
\providecommand{\natexlab}[1]{#1}

\bibitem[{Bai et~al.(2025)Bai, Chen, Liu, Wang, Ge, Song, Dang, Wang, Wang,
  Tang, Zhong, Zhu, Yang, Li, Wan, Wang, Ding, Fu, Xu, Ye, Zhang, Xie, Cheng,
  Zhang, Yang, Xu, and Lin}]{bai2025qwen25vltechnicalreport}
Bai, S.; Chen, K.; Liu, X.; Wang, J.; Ge, W.; Song, S.; Dang, K.; Wang, P.;
  Wang, S.; Tang, J.; Zhong, H.; Zhu, Y.; Yang, M.; Li, Z.; Wan, J.; Wang, P.;
  Ding, W.; Fu, Z.; Xu, Y.; Ye, J.; Zhang, X.; Xie, T.; Cheng, Z.; Zhang, H.;
  Yang, Z.; Xu, H.; and Lin, J. 2025.
\newblock Qwen2.5-VL Technical Report.
\newblock arXiv:2502.13923.

\bibitem[{Bai et~al.(2024)Bai, Wang, Xiao, He, Han, Zhang, and
  Shou}]{bai2024hallucination}
Bai, Z.; Wang, P.; Xiao, T.; He, T.; Han, Z.; Zhang, Z.; and Shou, M.~Z. 2024.
\newblock Hallucination of multimodal large language models: A survey.
\newblock \emph{arXiv preprint arXiv:2404.18930}.

\bibitem[{Bates, Hastie, and Tibshirani(2023)}]{bates2023cross}
Bates, S.; Hastie, T.; and Tibshirani, R. 2023.
\newblock Cross-validation: what does it estimate and how well does it do it?
\newblock \emph{Journal of the American Statistical Association}.

\bibitem[{Brier(1950)}]{glenn1950verification}
Brier, G.~W. 1950.
\newblock Verification of forecasts expressed in terms of probability.
\newblock \emph{Monthly Weather Review}, 78(1): 1--3.

\bibitem[{Cawley and Talbot(2010)}]{cawley2010over}
Cawley, G.~C.; and Talbot, N.~L. 2010.
\newblock On over-fitting in model selection and subsequent selection bias in
  performance evaluation.
\newblock \emph{The Journal of Machine Learning Research}, 11: 2079--2107.

\bibitem[{Chen and Guestrin(2016)}]{chen2016xgboost}
Chen, T.; and Guestrin, C. 2016.
\newblock Xgboost: A scalable tree boosting system.
\newblock In \emph{Proceedings of the 22nd acm sigkdd international conference
  on knowledge discovery and data mining}, 785--794.

\bibitem[{Chen et~al.(2024)Chen, Zhao, Luo, Yao, Li, and Zhou}]{chen2024halc}
Chen, Z.; Zhao, Z.; Luo, H.; Yao, H.; Li, B.; and Zhou, J. 2024.
\newblock Halc: Object hallucination reduction via adaptive focal-contrast
  decoding.
\newblock \emph{arXiv preprint arXiv:2403.00425}.

\bibitem[{Efron(1992)}]{efron1992bootstrap}
Efron, B. 1992.
\newblock Bootstrap methods: another look at the jackknife.
\newblock In \emph{Breakthroughs in statistics: Methodology and distribution},
  569--593. Springer.

\bibitem[{Favero et~al.(2024)Favero, Zancato, Trager, Choudhary, Perera,
  Achille, Swaminathan, and Soatto}]{favero2024multi}
Favero, A.; Zancato, L.; Trager, M.; Choudhary, S.; Perera, P.; Achille, A.;
  Swaminathan, A.; and Soatto, S. 2024.
\newblock Multi-Modal Hallucination Control by Visual Information Grounding.
\newblock In \emph{Proceedings of the IEEE/CVF Conference on Computer Vision
  and Pattern Recognition}, 14303--14312.

\bibitem[{Field and Welsh(2007)}]{field2007bootstrapping}
Field, C.~A.; and Welsh, A.~H. 2007.
\newblock Bootstrapping clustered data.
\newblock \emph{Journal of the Royal Statistical Society Series B: Statistical
  Methodology}, 69(3): 369--390.

\bibitem[{Gneiting and Raftery(2007)}]{gneiting2007strictly}
Gneiting, T.; and Raftery, A.~E. 2007.
\newblock Strictly proper scoring rules, prediction, and estimation.
\newblock \emph{Journal of the American statistical Association}, 102(477):
  359--378.

\bibitem[{Gu et~al.(2024)Gu, Zhang, Huang, Kou, Liu, Zhao, Liu, Zhang, Lin,
  Wang, Deng, Xie, Huang, Zhang, Lu, Wang, Zhang, Yuan, Duan, and
  Fang}]{gu2024lens}
Gu, C.; Zhang, W.; Huang, Z.; Kou, J.; Liu, Z.; Zhao, C.; Liu, C.; Zhang, L.;
  Lin, W.; Wang, Z.; Deng, J.; Xie, Y.; Huang, G.; Zhang, C.; Lu, X.; Wang, C.;
  Zhang, Z.; Yuan, H.; Duan, X.; and Fang, Y. 2024.
\newblock {LENS}: Layers of Evaluation of Hallucination in {GenAI} Systems.
\newblock In \emph{2024 7th International Conference on Universal Village
  (UV)}, 1--85.

\bibitem[{Guo et~al.(2017)Guo, Pleiss, Sun, and
  Weinberger}]{guo2017calibration}
Guo, C.; Pleiss, G.; Sun, Y.; and Weinberger, K.~Q. 2017.
\newblock On calibration of modern neural networks.
\newblock In \emph{International conference on machine learning}, 1321--1330.
  PMLR.

\bibitem[{Hilden and Gerds(2014)}]{hilden2014note}
Hilden, J.; and Gerds, T.~A. 2014.
\newblock A note on the evaluation of novel biomarkers: do not rely on
  integrated discrimination improvement and net reclassification index.
\newblock \emph{Statistics in medicine}, 33(19): 3405--3414.

\bibitem[{Huang et~al.(2024)Huang, Dong, Zhang, Wang, He, Wang, Lin, Zhang, and
  Yu}]{huang2024opera}
Huang, Q.; Dong, X.; Zhang, P.; Wang, B.; He, C.; Wang, J.; Lin, D.; Zhang, W.;
  and Yu, N. 2024.
\newblock Opera: Alleviating hallucination in multi-modal large language models
  via over-trust penalty and retrospection-allocation.
\newblock In \emph{Proceedings of the IEEE/CVF Conference on Computer Vision
  and Pattern Recognition}, 13418--13427.

\bibitem[{Kerr et~al.(2014)Kerr, Wang, Janes, McClelland, Psaty, and
  Pepe}]{kerr2014net}
Kerr, K.~F.; Wang, Z.; Janes, H.; McClelland, R.~L.; Psaty, B.~M.; and Pepe,
  M.~S. 2014.
\newblock Net reclassification indices for evaluating risk-prediction
  instruments: a critical review.
\newblock \emph{Epidemiology}, 25(1): 114--121.

\bibitem[{Leening et~al.(2014)Leening, Steyerberg, Van~Calster, D'Agostino~Sr,
  and Pencina}]{leening2014net}
Leening, M.~J.; Steyerberg, E.~W.; Van~Calster, B.; D'Agostino~Sr, R.~B.; and
  Pencina, M.~J. 2014.
\newblock Net reclassification improvement and integrated discrimination
  improvement require calibrated models: relevance from a marker and model
  perspective.
\newblock \emph{Statistics in Medicine}, 33(19): 3415--3418.

\bibitem[{Leng et~al.(2024)Leng, Zhang, Chen, Li, Lu, Miao, and
  Bing}]{leng2024mitigating}
Leng, S.; Zhang, H.; Chen, G.; Li, X.; Lu, S.; Miao, C.; and Bing, L. 2024.
\newblock Mitigating object hallucinations in large vision-language models
  through visual contrastive decoding.
\newblock In \emph{Proceedings of the IEEE/CVF Conference on Computer Vision
  and Pattern Recognition}, 13872--13882.

\bibitem[{Li et~al.(2023)Li, Du, Zhou, Wang, Zhao, and Wen}]{li2023evaluating}
Li, Y.; Du, Y.; Zhou, K.; Wang, J.; Zhao, X.; and Wen, J.-R. 2023.
\newblock Evaluating object hallucination in large vision-language models.
\newblock In \emph{Proceedings of the 2023 conference on empirical methods in
  natural language processing}, 292--305.

\bibitem[{Liu et~al.(2024{\natexlab{a}})Liu, Li, Li, and Lee}]{liu2024improved}
Liu, H.; Li, C.; Li, Y.; and Lee, Y.~J. 2024{\natexlab{a}}.
\newblock Improved baselines with visual instruction tuning.
\newblock In \emph{Proceedings of the IEEE/CVF conference on computer vision
  and pattern recognition}, 26296--26306.

\bibitem[{Liu et~al.(2024{\natexlab{b}})Liu, Li, Li, Li, Zhang, Shen, and
  Lee}]{liu2024llavanext}
Liu, H.; Li, C.; Li, Y.; Li, B.; Zhang, Y.; Shen, S.; and Lee, Y.~J.
  2024{\natexlab{b}}.
\newblock Llavanext: Improved reasoning, ocr, and world knowledge.

\bibitem[{Liu, Zheng, and Chen(2024)}]{liu2024paying}
Liu, S.; Zheng, K.; and Chen, W. 2024.
\newblock Paying more attention to image: A training-free method for
  alleviating hallucination in lvlms.
\newblock In \emph{European Conference on Computer Vision}, 125--140. Springer.

\bibitem[{Pencina et~al.(2008)Pencina, D'Agostino~Sr, D'Agostino~Jr, and
  Vasan}]{pencina2008evaluating}
Pencina, M.~J.; D'Agostino~Sr, R.~B.; D'Agostino~Jr, R.~B.; and Vasan, R.~S.
  2008.
\newblock Evaluating the added predictive ability of a new marker: from area
  under the ROC curve to reclassification and beyond.
\newblock \emph{Statistics in medicine}, 27(2): 157--172.

\bibitem[{Pencina, D'Agostino~Sr, and Steyerberg(2011)}]{pencina2011extensions}
Pencina, M.~J.; D'Agostino~Sr, R.~B.; and Steyerberg, E.~W. 2011.
\newblock Extensions of net reclassification improvement calculations to
  measure usefulness of new biomarkers.
\newblock \emph{Statistics in medicine}, 30(1): 11--21.

\bibitem[{Pepe et~al.(2015)Pepe, Fan, Feng, Gerds, and Hilden}]{pepe2015net}
Pepe, M.~S.; Fan, J.; Feng, Z.; Gerds, T.; and Hilden, J. 2015.
\newblock The net reclassification index (NRI): a misleading measure of
  prediction improvement even with independent test data sets.
\newblock \emph{Statistics in biosciences}, 7(2): 282--295.

\bibitem[{Platt(1999)}]{platt1999probabilistic}
Platt, J.~C. 1999.
\newblock Probabilistic outputs for support vector machines and comparisons to
  regularized likelihood methods.
\newblock \emph{Advances in large margin classifiers}, 10(3): 61--74.

\bibitem[{Radford et~al.(2021)Radford, Kim, Hallacy, Ramesh, Goh, Agarwal,
  Sastry, Askell, Mishkin, Clark et~al.}]{radford2021learning}
Radford, A.; Kim, J.~W.; Hallacy, C.; Ramesh, A.; Goh, G.; Agarwal, S.; Sastry,
  G.; Askell, A.; Mishkin, P.; Clark, J.; et~al. 2021.
\newblock Learning transferable visual models from natural language
  supervision.
\newblock In \emph{International conference on machine learning}, 8748--8763.
  PmLR.

\bibitem[{Roberts et~al.(2017)Roberts, Bahn, Ciuti, Boyce, Elith,
  Guillera-Arroita, Hauenstein, Lahoz-Monfort, Schr{\"o}der, Thuiller
  et~al.}]{roberts2017cross}
Roberts, D.~R.; Bahn, V.; Ciuti, S.; Boyce, M.~S.; Elith, J.; Guillera-Arroita,
  G.; Hauenstein, S.; Lahoz-Monfort, J.~J.; Schr{\"o}der, B.; Thuiller, W.;
  et~al. 2017.
\newblock Cross-validation strategies for data with temporal, spatial,
  hierarchical, or phylogenetic structure.
\newblock \emph{Ecography}, 40(8): 913--929.

\bibitem[{Steyerberg et~al.(2010)Steyerberg, Vickers, Cook, Gerds, Gonen,
  Obuchowski, Pencina, and Kattan}]{steyerberg2010assessing}
Steyerberg, E.~W.; Vickers, A.~J.; Cook, N.~R.; Gerds, T.; Gonen, M.;
  Obuchowski, N.; Pencina, M.~J.; and Kattan, M.~W. 2010.
\newblock Assessing the performance of prediction models: a framework for
  traditional and novel measures.
\newblock \emph{Epidemiology}, 21(1): 128--138.

\bibitem[{Varma and Simon(2006)}]{varma2006bias}
Varma, S.; and Simon, R. 2006.
\newblock Bias in error estimation when using cross-validation for model
  selection.
\newblock \emph{BMC bioinformatics}, 7(1): 91.

\bibitem[{Varoquaux et~al.(2017)Varoquaux, Raamana, Engemann, Hoyos-Idrobo,
  Schwartz, and Thirion}]{varoquaux2017assessing}
Varoquaux, G.; Raamana, P.~R.; Engemann, D.~A.; Hoyos-Idrobo, A.; Schwartz, Y.;
  and Thirion, B. 2017.
\newblock Assessing and tuning brain decoders: cross-validation, caveats, and
  guidelines.
\newblock \emph{NeuroImage}, 145: 166--179.

\bibitem[{Wang et~al.(2023)Wang, Wang, Xu, Zhang, Gu, Jia, Wang, Xu, Yan, Zhang
  et~al.}]{wang2023amber}
Wang, J.; Wang, Y.; Xu, G.; Zhang, J.; Gu, Y.; Jia, H.; Wang, J.; Xu, H.; Yan,
  M.; Zhang, J.; et~al. 2023.
\newblock Amber: An llm-free multi-dimensional benchmark for mllms
  hallucination evaluation.
\newblock \emph{arXiv preprint arXiv:2311.07397}.

\bibitem[{Yang et~al.(2025)Yang, Li, Cao, and Xu}]{yang2025understanding}
Yang, T.; Li, Z.; Cao, J.; and Xu, C. 2025.
\newblock Understanding and Mitigating Hallucination in Large Vision-Language
  Models via Modular Attribution and Intervention.
\newblock In \emph{International Conference on Learning Representations}.

\bibitem[{Yin, Si, and Wang(2025)}]{yin2025clearsight}
Yin, H.; Si, G.; and Wang, Z. 2025.
\newblock Clearsight: Visual signal enhancement for object hallucination
  mitigation in multimodal large language models.
\newblock In \emph{Proceedings of the Computer Vision and Pattern Recognition
  Conference}, 14625--14634.

\bibitem[{Yin et~al.(2024)Yin, Fu, Zhao, Li, Sun, Xu, and Chen}]{yin2024survey}
Yin, S.; Fu, C.; Zhao, S.; Li, K.; Sun, X.; Xu, T.; and Chen, E. 2024.
\newblock A survey on multimodal large language models.
\newblock \emph{National Science Review}, 11(12): nwae403.

\bibitem[{Yu et~al.(2024)Yu, Yao, Zhang, He, Han, Cui, Hu, Liu, Zheng, Sun
  et~al.}]{yu2024rlhf}
Yu, T.; Yao, Y.; Zhang, H.; He, T.; Han, Y.; Cui, G.; Hu, J.; Liu, Z.; Zheng,
  H.-T.; Sun, M.; et~al. 2024.
\newblock Rlhf-v: Towards trustworthy mllms via behavior alignment from
  fine-grained correctional human feedback.
\newblock In \emph{Proceedings of the IEEE/CVF Conference on Computer Vision
  and Pattern Recognition}, 13807--13816.

\bibitem[{Zadrozny and Elkan(2002)}]{zadrozny2002transforming}
Zadrozny, B.; and Elkan, C. 2002.
\newblock Transforming classifier scores into accurate multiclass probability
  estimates.
\newblock In \emph{Proceedings of the eighth ACM SIGKDD international
  conference on Knowledge discovery and data mining}, 694--699.

\bibitem[{Zhao et~al.(2025)Zhao, Zhang, Sun, Feng, and Tan}]{zhao2025tell}
Zhao, J.; Zhang, F.; Sun, X.; Feng, C.; and Tan, Z. 2025.
\newblock Tell Model Where to Look: Mitigating Hallucinations in MLLMs by
  Vision-Guided Attention.
\newblock \emph{arXiv preprint arXiv:2511.20032}.

\bibitem[{Zhou et~al.(2024)Zhou, Cui, Rafailov, Finn, and
  Yao}]{zhou2024aligning}
Zhou, Y.; Cui, C.; Rafailov, R.; Finn, C.; and Yao, H. 2024.
\newblock Aligning modalities in vision large language models via preference
  fine-tuning.
\newblock \emph{arXiv preprint arXiv:2402.11411}.

\end{thebibliography}

\clearpage
%
%
\clearpage
\appendix
\setcounter{secnumdepth}{2}

\section{Motivating Diagnostics and Policy Accuracy}
\label{app:table1}

This section defines the rows of Table~\ref{tab:motivation} and states
which accuracy each row reports. All rows use the $9{,}000$ Full POPE
questions with LLaVA-1.5-7B.

\paragraph{Executed policies.}
The baseline row is the first-token decision
$\mathbf{1}\{m_B>0\}$, the decision rule used for every margin and RIV
in this paper, and is correct on $84.64\%$ of questions.
The VGA row parses the answers generated by the released VGA code as
Yes or No ($7{,}795$ of $9{,}000$ correct, $86.61\%$).
The VAF row uses the released ClearSight prompt and answer parsing
($7{,}782$ of $9{,}000$, $86.47\%$).
Because both intervention rows parse generated answers while the
baseline row uses the first-token decision, their $\Delta$ is a
difference between reported accuracies, not a matched-runner gain.
Matched comparisons give the following. Under the first-token rule,
against baseline margins extracted by the same runner, VGA moves from
$84.64\%$ to $86.60\%$ ($+1.96$) and VAF from $84.63\%$ to $83.01\%$
($-1.62$); these are the changes plotted in
Figure~\ref{fig:acc_riv}. Parsing the generated answers of the VGA
runner with and without the intervention gives $85.22\%$ and $86.61\%$
($+1.39$).

\paragraph{Response-free diagnostics.}
Each diagnostic predicts the label from baseline-side information
alone, never from an intervention output, and is thresholded at $1/2$.
The rows are cumulative where marked with ``$+$''.
\begin{itemize}
    \item \emph{Raw decision}: $\mathbf{1}\{m_B>0\}$, the baseline policy itself.
    \item \emph{Global calibration}: a logistic map from $m_B$ to a probability, shared by all targets.
    \item \emph{$+$ target prior}: adds the training-fold positive rate of the queried target.
    \item \emph{$+$ target intercept}: lets the calibration intercept vary by target.
    \item \emph{$+$ target slope}: additionally lets the slope on $m_B$ vary by target. This row is the target-conditioned calibration quoted in the introduction.
    \item \emph{Target isotonic}: a separate isotonic map from $m_B$ to a probability for each target, the $q_{\mathrm{iso}}$ of Equation~\ref{eq:reference}.
\end{itemize}
The diagnostics require labels, so they measure what baseline-side
information can reach under label fitting; they are not deployable
policies.

\paragraph{Fold protocol.}
All diagnostics use the same five source-image-grouped folds as the
main evaluation, with every supervised step fitted within the training
partition of each fold. An earlier target-internal, question-level
protocol placed questions from the same image in both fitting and
evaluation folds: all $500$ source images appeared in more than one
fold and $467$ appeared in all five. Under that protocol the
target-isotonic diagnostic reaches $89.43\%$ rather than $86.94\%$,
which illustrates the transfer effect of source-image grouping in a
setting that does not involve the intervention response at all.

\section{Baseline-Compression Identification Details}
\label{app:compression_result}

\subsection{Proof of the Baseline-Compression Proposition}
\label{app:compression_proof}

\begin{proof}
Because $\rho=r(Z)$ is deterministic given $Z$,
\begin{equation}
    H(\rho\mid Z)=0
    \qquad\text{and}\qquad
    H(\rho\mid Y,Z)=0.
\end{equation}
Therefore,
\begin{equation}
\begin{aligned}
    I(Y;\rho\mid Z)
    &=
    H(\rho\mid Z)-H(\rho\mid Y,Z)\\
    &=0.
\end{aligned}
\end{equation}

It remains to show that positive conditional information can arise after a non-injective compression. Consider
\begin{equation}
    m_B\sim\operatorname{Unif}\{-2,-1,1,2\},
    \qquad
    Y=\mathbf{1}\{|m_B|=2\},
\end{equation}
and define
\begin{equation}
    Z=m_B,
    \qquad
    S=\operatorname{sign}(m_B),
    \qquad
    \rho=m_B.
\end{equation}
The response is a deterministic function of $Z$, and hence $I(Y;\rho\mid Z)=0$.

For either value of $S$, the two compatible values of $m_B$ occur with equal probability and have opposite labels. Consequently,
\begin{equation}
    \Pr(Y=1\mid S)=\frac{1}{2}
\end{equation}
and
\begin{equation}
    H(Y\mid S)=\log 2.
\end{equation}
In contrast, observing $\rho=m_B$ determines $Y$ exactly, so
\begin{equation}
    H(Y\mid S,\rho)=0.
\end{equation}
Thus,
\begin{equation}
\begin{aligned}
    I(Y;\rho\mid S)
    &=
    H(Y\mid S)-H(Y\mid S,\rho)\\
    &=
    \log 2
    >
    0.
\end{aligned}
\end{equation}

For a Bayes-optimal probabilistic predictor, expected negative log-likelihood given information $A$ equals the conditional entropy:
\begin{equation}
    \mathcal{L}^{\star}(A)
    =
    H(Y\mid A).
\end{equation}
It follows that
\begin{equation}
\begin{aligned}
    \mathcal{L}^{\star}(S)
    -
    \mathcal{L}^{\star}(S,\rho)
    &=
    H(Y\mid S)-H(Y\mid S,\rho)\\
    &=
    I(Y;\rho\mid S).
\end{aligned}
\end{equation}
Using the full declared state instead gives
\begin{equation}
\begin{aligned}
    \mathcal{L}^{\star}(Z)
    -
    \mathcal{L}^{\star}(Z,\rho)
    &=
    H(Y\mid Z)-H(Y\mid Z,\rho)\\
    &=
    I(Y;\rho\mid Z)\\
    &=0.
\end{aligned}
\end{equation}
\end{proof}

\subsection{Exact Risks in the Counterexample}
\label{app:compression_counterexample_details}

The corresponding intervention can be written as
\begin{equation}
    m_{\mathcal I}=2m_B,
    \qquad
    \rho_{\mathcal I}
    =
    m_{\mathcal I}-m_B
    =
    m_B.
\end{equation}
Thus, the response contains no information unavailable in the raw baseline margin.

A response-free Bayes predictor observing only $S=\operatorname{sign}(m_B)$ assigns probability $1/2$ to $Y=1$ for every sample. Its Bayes accuracy and NLL are therefore
\begin{equation}
    \operatorname{Acc}(q_0)=\frac{1}{2},
    \qquad
    \mathcal{L}(q_0)=\log 2.
\end{equation}
Because $\rho_{\mathcal I}=m_B$, a response-aware predictor recovers the label rule
\begin{equation}
    Y=\mathbf{1}\{|\rho_{\mathcal I}|=2\}.
\end{equation}
Hence,
\begin{equation}
    \operatorname{Acc}(q_1)=1,
    \qquad
    \mathcal{L}(q_1)=0.
\end{equation}

The example is deliberately minimal. It does not claim that target-specific isotonic calibration is equivalent to retaining only the sign of $m_B$. It establishes that positive predictive improvement relative to a non-injective baseline representation is insufficient for identifying intervention-specific information.

\subsection{Brier-Risk Analogue}
\label{app:brier_identity}

For binary $Y$, define
\begin{equation}
    \eta_S
    =
    \Pr(Y=1\mid S),
    \qquad
    \eta_{S,\rho}
    =
    \Pr(Y=1\mid S,\rho).
\end{equation}
The Bayes-optimal Brier-risk reduction from observing $\rho$ is
\begin{equation}
\begin{aligned}
    &
    \mathbb{E}\!\left[(Y-\eta_S)^2\right]
    -
    \mathbb{E}\!\left[(Y-\eta_{S,\rho})^2\right]\\
    &\qquad=
    \mathbb{E}\!\left[
        \left(
            \eta_{S,\rho}-\eta_S
        \right)^2
    \right]
    \geq 0.
\end{aligned}
\label{eq:brier_population_identity}
\end{equation}
The inequality is strict whenever observing $\rho$ changes the conditional label probability on a set of positive probability.

If $\rho=r(Z)$ is deterministic given the full state, then
\begin{equation}
    \Pr(Y=1\mid Z,\rho)=\Pr(Y=1\mid Z),
\end{equation}
and the corresponding full-reference Brier-risk reduction is zero.

These are population identities for Bayes-optimal prediction. Finite-family empirical improvements may additionally reflect estimation, representation, optimization, regularization, and model-selection effects.

\section{Evaluation Metrics}
\label{app:metrics}

Let $q_{0,i}$ and $q_{1,i}$ denote the paired out-of-fold probabilities produced by the response-free and response-aware predictors for sample $i$. Metrics are computed after concatenating predictions across all outer test folds.

For numerical stability, log-loss probabilities are clipped as
\begin{equation}
    \widetilde q_{a,i}
    =
    \min\!
    \left\{
        1-\epsilon,
        \max\{\epsilon,q_{a,i}\}
    \right\},
    \qquad
    a\in\{0,1\},
\end{equation}
with $\epsilon=10^{-8}$ fixed before evaluation, so that probabilities entering the log-loss are clipped to $[10^{-8},\,1-10^{-8}]$.

The negative log-likelihood is
\begin{equation}
\begin{aligned}
    \mathcal{L}(q_a)
    =
    -\frac{1}{n}
    \sum_{i=1}^{n}
    \Big[
        y_i\log \widetilde q_{a,i}
        +
        (1-y_i)\log(1-\widetilde q_{a,i})
    \Big].
\end{aligned}
\end{equation}
Its RIV is oriented so that positive values denote improvement:
\begin{equation}
    \operatorname{RIV}_{\mathrm{NLL}}
    =
    \mathcal{L}(q_0)
    -
    \mathcal{L}(q_1).
\end{equation}

The Brier score is
\begin{equation}
    \operatorname{Brier}(q_a)
    =
    \frac{1}{n}
    \sum_{i=1}^{n}
    (q_{a,i}-y_i)^2,
\end{equation}
with
\begin{equation}
    \operatorname{RIV}_{\mathrm{Brier}}
    =
    \operatorname{Brier}(q_0)
    -
    \operatorname{Brier}(q_1).
\end{equation}

Using a probability threshold of $1/2$, accuracy is
\begin{equation}
    \operatorname{Acc}(q_a)
    =
    \frac{1}{n}
    \sum_{i=1}^{n}
    \mathbf{1}
    \left\{
        \mathbf{1}\{q_{a,i}\geq 1/2\}
        =
        y_i
    \right\},
\end{equation}
and
\begin{equation}
    \operatorname{RIV}_{\mathrm{Acc}}
    =
    \operatorname{Acc}(q_1)
    -
    \operatorname{Acc}(q_0).
\end{equation}

The AUROC contrast is
\begin{equation}
    \operatorname{RIV}_{\mathrm{AUROC}}
    =
    \operatorname{AUROC}(q_1)
    -
    \operatorname{AUROC}(q_0).
\end{equation}
Unlike NLL, Brier, and accuracy, AUROC is not an average of per-observation losses. Its clustered interval therefore cannot be obtained from the paired sample-level differences $d_i$ used elsewhere; the procedure we use instead is described in Appendix~\ref{app:auroc_results}.

NLL is the primary outcome and the inner-fold model-selection objective. Brier score is a secondary proper-score outcome. Accuracy and AUROC are supplementary threshold-specific and ranking metrics, respectively.

\section{Evaluation Protocol}
\label{app:evaluation_protocol}

\subsection{Source-Image-Grouped Nested Cross-Fitting}
\label{app:grouped_crossfitting}

Let $G_i$ denote the source-image identifier associated with sample $i$. For each outer fold $k$, the training and test partitions satisfy
\begin{equation}
\{G_i:i\in\mathcal D_{\mathrm{outer,train}}^{(k)}\}
\cap
\{G_i:i\in\mathcal D_{\mathrm{outer,test}}^{(k)}\}
=\varnothing .
\end{equation}
The same condition is enforced within each outer-training partition for the grouped inner folds.

Our primary POPE specification uses five outer folds and four inner folds. For each outer fold:

\begin{enumerate}
    \item Construct four source-image-grouped inner folds using only the outer-training partition.
    \item Fit all supervised preprocessing, including target-specific isotonic mappings, separately within each inner-training partition.
    \item Fit each candidate configuration for $q_0$ and $q_1$ and evaluate it on the corresponding inner-validation partition.
    \item Select configurations by aggregated inner-fold NLL. The $q_1$ candidate set includes the fitted response-free identity option.
    \item Refit the selected preprocessing and predictors on the full outer-training partition.
    \item Evaluate on the source-image-disjoint outer-test partition.
\end{enumerate}

The same inner and outer fold assignments are used for $q_0$ and $q_1$. After all outer folds are completed, predictions are concatenated so that each sample has one paired response-free and response-aware out-of-fold prediction.

The identity option prevents selection from being mechanically forced to use $\rho_{\mathcal I}$. It does not guarantee non-decreasing outer-fold performance because inner estimates remain subject to sampling and model-selection variability.

\subsection{Clustered Inference}
\label{app:clustered_inference}

Let
\begin{equation}
    d_i^{\mathrm{NLL}}
    =
    \ell_{\mathrm{NLL}}(y_i,q_{0,i})
    -
    \ell_{\mathrm{NLL}}(y_i,q_{1,i})
\end{equation}
denote the paired sample-level NLL improvement. The point estimate is
\begin{equation}
    \widehat{\operatorname{RIV}}_{\mathrm{NLL}}
    =
    \frac{1}{n}
    \sum_{i=1}^{n}
    d_i^{\mathrm{NLL}}.
\end{equation}

For image-clustered inference, source-image identifiers are resampled with replacement. All questions belonging to a sampled image are retained together. The RIV statistic is recomputed from the resampled observations. Percentile confidence intervals are obtained from the resulting bootstrap distribution.

The same sampled clusters are used for $q_0$, $q_1$, and all specification contrasts within a bootstrap replicate. This common resampling preserves the paired dependence among predictions and conditions.

Target-clustered intervals are computed analogously by resampling queried target categories. Image-clustered inference is primary for claims concerning transfer to unseen source images. Target-clustered inference is reported as a sensitivity analysis for dependence among repeated object categories.

These intervals condition on the fitted cross-fitting procedure and quantify uncertainty over held-out source groups. The bootstrap does not reconstruct fold assignments, refit supervised preprocessing, repeat hyperparameter selection, or retrain the predictors within each bootstrap replicate. Repeated grouped partitions are analyzed separately to quantify sensitivity to fold construction and model selection. The cluster-bootstrap intervals should therefore be interpreted as uncertainty over held-out source groups conditional on the fitted cross-fitting procedure, rather than as full pipeline-level uncertainty intervals.

\section{Specification Contrasts}
\label{app:specification_contrasts}

Let
\begin{equation}
    \widehat R_A,\quad
    \widehat R_B,\quad
    \widehat R_C,\quad
    \widehat R_D
\end{equation}
denote the estimated RIV values for Conditions A--D under a fixed metric.

Reference sensitivity under sample-level and grouped evaluation is measured by
\begin{equation}
\begin{aligned}
    \Delta_{\mathrm{ref}}^{\mathrm{sample}}
    &=
    \widehat R_A-\widehat R_B,\\
    \Delta_{\mathrm{ref}}^{\mathrm{group}}
    &=
    \widehat R_C-\widehat R_D.
\end{aligned}
\label{eq:reference_contrasts}
\end{equation}

Split sensitivity under compressed and margin-preserving references is measured by
\begin{equation}
\begin{aligned}
    \Delta_{\mathrm{split}}^{\mathrm{cmp}}
    &=
    \widehat R_A-\widehat R_C,\\
    \Delta_{\mathrm{split}}^{\mathrm{raw}}
    &=
    \widehat R_B-\widehat R_D.
\end{aligned}
\label{eq:split_contrasts}
\end{equation}

The reference-by-split interaction is
\begin{equation}
\begin{aligned}
    \Delta_{\mathrm{int}}
    &=
    \Delta_{\mathrm{ref}}^{\mathrm{sample}}
    -
    \Delta_{\mathrm{ref}}^{\mathrm{group}}\\
    &=
    (\widehat R_A-\widehat R_B)
    -
    (\widehat R_C-\widehat R_D).
\end{aligned}
\label{eq:specification_interaction}
\end{equation}

All contrasts are computed within common image-cluster bootstrap replicates. For bootstrap replicate $b$, the four condition-specific RIV values are first recomputed using the same sampled image clusters, after which the contrasts in Equations~\ref{eq:reference_contrasts}--\ref{eq:specification_interaction} are evaluated.

These contrasts characterize specification sensitivity and are not interpreted as an additive causal decomposition. In particular, the A--B and A--C changes need not sum to the A--D change because reference representation and transfer unit can interact.

\section{Implementation Details}
\label{app:implementation}

\subsection{Models and Intervention Code}
\label{app:impl_code}

The evaluated checkpoints are LLaVA-1.5-7B
(\texttt{liuhaotian/llava-v1.5-7b}), LLaVA-1.5-13B
(\texttt{liuhaotian/llava-v1.5-13b}), LLaVA-NeXT-8B
(\texttt{lmms-lab/llama3-llava-next-8b}), and Qwen2.5-VL-7B
(\texttt{Qwen/Qwen2.5-VL-7B-Instruct}).
Table~\ref{tab:implementation} lists the code behind each intervention.
For every pair, baseline and intervened margins come from the same
runner, so RIV and the accuracy change are computed within a runner;
absolute accuracies are not compared across runners.

\begin{table}[tbp]
\centering
{
\small
\setlength{\tabcolsep}{3pt}
\begin{tabular*}{\columnwidth}{@{\extracolsep{\fill}}llll@{}}
\toprule
Intervention & Backbones & Code & Commit \\
\midrule
VGA  & 7B, 13B, Qwen & official & \texttt{e800fa76} \\
VGA  & NeXT & official & \texttt{e800fa76}$^{a}$ \\
VAF  & 7B & official & \texttt{5466c945} \\
VAF  & NeXT, Qwen & our port & -- \\
PAI  & 7B & official & \texttt{9bbd8bd5} \\
VCD  & 7B & official & \texttt{d6568ff8} \\
M3ID & 7B & ours & -- \\
\bottomrule
\end{tabular*}
}
\caption{
Code used for each intervention. 7B and 13B denote LLaVA-1.5, NeXT
denotes LLaVA-NeXT-8B, and Qwen denotes Qwen2.5-VL-7B. VAF's official
code is ClearSight. ``Our port'' is an attention-compatible
reimplementation for backbones that the released VAF code does not
support; M3ID has no public code. $^{a}$With the LLaVA-NeXT codebase at
\texttt{df179663}.
}
\label{tab:implementation}
\end{table}

\paragraph{VGA and VAF.}
All VGA settings follow the released VGA code. For LLaVA-1.5-13B we use
its 13B branch: intervention layers $4$--$23$ (the 7B branch uses
$2$--$15$), attention coefficient $0.2$, \texttt{simg} head balancing,
contrastive coefficient $0.02$, and seed $17$.
Because the released VAF implementation does not support LLaVA-NeXT or
Qwen2.5-VL, LLaVA-NeXT/VAF and Qwen/VAF use attention-compatible ports
in our codebase
(\texttt{run\_llava\_next\_visual\_attn\_\allowbreak question\_subset.py}
and \texttt{run\_qwen25\_vl\_vaf\_\allowbreak question\_subset.py});
results for these two pairs evaluate our ports rather than the released
VAF implementation.

\paragraph{PAI.}
We use the official prompt template and settings for LLaVA-1.5 and
extract $m_B$ and $m_{\mathcal I}$ in one pass of our runtime. This
runner's baseline accuracy ($84.86\%$) differs from that of the canonical
LLaVA-1.5 runner ($84.64\%$); as for the two Qwen rows of
Table~\ref{tab:amber_full_results}, RIV and the accuracy change are
computed within the runner.

\paragraph{M3ID.}
No code is released, so we implement its mutual-information decoding,
\begin{equation}
\hat\ell = \ell_c + \frac{1-\gamma}{\gamma}\,(\ell_c - \ell_u),
\qquad
\gamma = \exp\!\bigl(-\lambda\,(t + t_0)\bigr),
\end{equation}
where $\ell_c$ and $\ell_u$ are the next-token logits with and without
the image. We use the POPE setting $\lambda=0.02$, $t_0=10$, and $t=1$
for the first answer token, so $\gamma=0.8025$ and
$(1-\gamma)/\gamma=0.2461$; the form $t - t_0$ would give $\gamma>1$ at
the first token. The intervened margin is the Yes--No margin of
$\hat\ell$. The confidence gate is disabled ($\alpha=1$), so the
correction applies to every question; results therefore describe M3ID
without confidence gating. The original evaluation used LLaVA-v1.3, so
our LLaVA-1.5 run is an extension. Its baseline accuracy ($84.61\%$)
matches the canonical runner to within $0.04$ points.

\paragraph{VCD.}
We run the released VCD code of \citet{leng2024mitigating}.
For RIV we use a deterministic contrastive Yes--No margin taken before
the plausibility cutoff, so the response is the change in the
contrastive margin relative to the baseline margin.

\subsection{Software and Hardware}
\label{app:impl_software}

Where the run environment was recorded, margin extraction used
Transformers $4.31.0$ (AMBER LLaVA-1.5 with VGA and VAF, VCD, and
LLaVA-1.5-13B/VGA), $4.37.0$ (PAI), and $4.52.4$ (AMBER Qwen2.5-VL).
All evaluation, simulation, and inference use XGBoost $3.2.0$ and
scikit-learn $1.2.2$.
The analyses were run on NVIDIA RTX A6000 GPUs (48\,GB each) on a
server with two Intel Xeon Gold 6248R CPUs (96 logical cores) and
503\,GiB RAM, running Ubuntu 20.04.6 LTS.
Complete configurations, fold assignments, out-of-fold predictions, and
bootstrap artifacts are released with our code.

\section{Experimental Details}
\label{app:experimental_details}

Unless otherwise stated, accuracy RIV is defined as $\operatorname{Acc}(q_1)-\operatorname{Acc}(q_0)$. Proper-score RIV is oriented so that positive values denote improvement:
\begin{equation}
\begin{aligned}
    \operatorname{RIV}_{\mathrm{NLL}}
    &=
    \mathcal{L}(q_0)-\mathcal{L}(q_1),\\
    \operatorname{RIV}_{\mathrm{Brier}}
    &=
    \operatorname{Brier}(q_0)-\operatorname{Brier}(q_1).
\end{aligned}
\label{eq:appendix_riv_orientation}
\end{equation}

\subsection{Dataset Structure}
\label{app:dataset_structure}

Because image-clustered inference is our primary uncertainty quantification, the number of clusters and the number of items per cluster are part of the evaluation setting. Table~\ref{tab:dataset_structure} reports both. POPE has an exactly balanced per-image question set; AMBER does not, so its image-clustered bootstrap resamples clusters of unequal size.

\begin{table}[tbp]
\centering
{
\small
\setlength{\tabcolsep}{4pt}
\begin{tabular*}{\columnwidth}{@{\extracolsep{\fill}}lrrl@{}}
\toprule
Benchmark & Items & Source images & Items/image \\
\midrule
Full POPE & $9{,}000$ & $500$ & exactly $18$ \\
AMBER (disc.) & $14{,}216$ & $1{,}004$ & mean $14.16$ \\
\bottomrule
\end{tabular*}
}
\caption{
Evaluation structure of the two benchmarks. Source images are the resampling clusters for all primary intervals and the grouping unit for both the inner and outer folds of the nested cross-fitting procedure.
}
\label{tab:dataset_structure}
\end{table}

\subsection{Feature Sets}
\label{app:feature_sets}

Let $q_{\mathrm{iso}}$ denote the target-specific isotonic probability estimated within the relevant training partition, and let $s_{\mathrm{iso}}=\operatorname{logit}(\operatorname{clip}(q_{\mathrm{iso}},\epsilon,1-\epsilon))$ with $\epsilon=10^{-5}$, so that the logit is finite. The primary response-free feature set is
\begin{equation}
\mathcal F_0=
\bigl\{
m_B,\,
s_{\mathrm{iso}},\,
\operatorname{onehot}(T),\,
c_{\mathrm{CLIP}}
\bigr\},
\end{equation}
corresponding to the declared reference $Z_{\mathrm{pri}}$ of Equation~\ref{eq:reference}. The response-aware feature set augments this reference with the response and its two declared interaction terms, as in Equation~\ref{eq:features},
\begin{equation}
\mathcal{F}_1
=
\mathcal{F}_0
\cup
\bigl\{
\rho_{\mathcal{I}},\;
\rho_{\mathcal{I}}\cdot s_{\mathrm{iso}},\;
\rho_{\mathcal{I}}\cdot c_{\mathrm{CLIP}}
\bigr\}.
\end{equation}
All supervised transformations, including target-specific isotonic mappings, are fitted using only the relevant training partition. No validation- or test-set labels are used to construct these features.

\subsection{Predictor and Selection Details}
\label{app:predictor_details}

Table~\ref{tab:predictor_grids} reports the complete candidate set for each predictor family. Within a family, $q_0$ and $q_1$ search the same grid, so the RIV estimate is symmetric in grid size: a larger grid gives the response-free and response-aware predictors equal additional freedom. The grids were fixed before the family comparison and were chosen to span the conventional operating range of each family rather than to equalize candidate counts.

\begin{table}[tbp]
\centering
{
\small
\setlength{\tabcolsep}{3pt}
\begin{tabular*}{\columnwidth}{@{\extracolsep{\fill}}lrl@{}}
\toprule
Family & Cand. & Search space \\
\midrule
Logistic & $3$ &
\shortstack[l]{$C\in\{0.1,1,10\}$; liblinear;\\ \texttt{max\_iter} $200$} \\
\addlinespace
Spline-logistic & $4$ &
\shortstack[l]{knots $\in\{3,5\}$; degree $3$; linear\\ extrapolation; $C\in\{0.1,1\}$} \\
\addlinespace
MLP & $4$ &
\shortstack[l]{one hidden layer, units $\in\{16,32\}$;\\ ReLU; Adam; $\alpha\in\{10^{-4},10^{-3}\}$;\\ \texttt{max\_iter} $120$; early stopping off} \\
\addlinespace
XGBoost & $6$ &
\shortstack[l]{depth $\in\{3,6,10\}$; learning rate\\ $\in\{0.05,0.1\}$; $200$ trees; $\lambda=1$;\\ \texttt{hist} tree method} \\
\bottomrule
\end{tabular*}
}
\caption{
Predictor-family candidate sets. Non-XGBoost families use the scikit-learn implementations with matched folds, preprocessing, and selection objective. The response-aware candidate set additionally contains the fitted response-free predictor as an identity option, so $q_1$ has one more candidate than $q_0$ in every family.
}
\label{tab:predictor_grids}
\end{table}

The response-aware candidate set includes the fitted response-free predictor as an identity candidate. If every response-aware candidate has worse aggregated inner-fold NLL, the identity candidate is selected. This prevents forced response use during inner selection but does not guarantee non-degradation on an outer test fold.

\paragraph{MLP training length.}
The MLP configuration of Table~\ref{tab:predictor_grids} uses \texttt{max\_iter}$=120$ with early stopping disabled, below the scikit-learn default, and its response-free NLL is the highest of the four families under both conditions (Table~\ref{tab:absolute_nll}). Because a near-zero RIV from an undertrained predictor would be uninformative, we repeated the full ten-partition Condition-A and Condition-D comparison with \texttt{max\_iter}$=500$, holding every other element of the procedure fixed. Table~\ref{tab:mlp_maxiter} reports both settings. The estimates are unchanged in magnitude and the $A-D$ contrast remains an order of magnitude below the XGBoost contrast, so the near-zero MLP result is a property of the family as configured here and not an artifact of truncated optimization.

\begin{table}[tbp]
\centering
{
\small
\setlength{\tabcolsep}{3pt}
\begin{tabular*}{\columnwidth}{@{\extracolsep{\fill}}lrr@{}}
\toprule
Quantity & \texttt{max\_iter}$\,{=}\,120$ & \texttt{max\_iter}$\,{=}\,500$ \\
\midrule
Cond.\ A & $+.000316\;(.001054)$ & $+.000490\;(.001063)$ \\
Cond.\ D & $-.000316\;(.001683)$ & $-.000220\;(.003051)$ \\
$A-D$ & $+.000632$ & $+.000710$ \\
Seeds with $A>D$ & -- & $3/10$ \\
\bottomrule
\end{tabular*}
}
\caption{
MLP training-length sensitivity over the same ten matched partitions, in NLL-RIV with seed-level standard deviation in parentheses. The $120$-iteration row is the configuration reported in the main text. Under $500$ iterations the mean $A-D$ contrast is positive but Condition A exceeds Condition D in only $3$ of $10$ seeds, against $10$ of $10$ for XGBoost: the mean is carried by a small number of partitions rather than by a consistent ordering, which is the direct form of the statement that the MLP contrast is not distinguishable from zero.
}
\label{tab:mlp_maxiter}
\end{table}

CLIP similarity is computed using \texttt{openai/clip-vit-large-patch14} with the prompt \texttt{a photo of a \{target\}}. CLIP is part of the primary declared response-free reference, not a required component of the evaluation; its sensitivity is evaluated separately in Appendix~\ref{app:reference_sensitivity}. Confidence intervals use $2{,}000$ paired cluster-bootstrap replicates with seed $20260720$. The same sampled clusters are used for $q_0$, $q_1$, and all paired specification contrasts within each replicate.

\section{Supplementary POPE Results}
\label{app:pope_results}

Several tables in this section report raw NLL, Brier, and RIV values; the others use the $10^{-3}$ units of the main text. Every caption states its unit.

\subsection{Full Specification-Study Results}
\label{app:spec_results_full}

Table~\ref{tab:full_primary_results} reports the absolute out-of-fold performance and complete clustered intervals underlying Table~\ref{tab:pope_specification}. The main text emphasizes the paired RIV contrasts; here we additionally report absolute $q_0$ and $q_1$ performance and target-clustered sensitivity intervals.

\begin{table*}[tbp]
\centering
{
\small
\setlength{\tabcolsep}{2.5pt}

\begin{tabular}{clccc}
\toprule
\multicolumn{5}{l}{\textit{(a) Absolute out-of-fold performance}} \\
\addlinespace
Cond.
& Specification
& $q_0$: Acc./NLL/Br.
& $q_1$: Acc./NLL/Br.
& Acc.\ RIV \\
\midrule
A & Cmp/Smp
& $.9073/.214693/.065631$
& $.9413/.157235/.044452$
& $+3.400$ \\
B & Raw/Smp
& $.9384/.165003/.047988$
& $.9529/.139335/.038529$
& $+1.444$ \\
C & Cmp/Img
& $.8788/.299232/.090132$
& $.8802/.298911/.090452$
& $+0.144$ \\
D & Raw/Img
& $.8803/.281809/.085937$
& $.8824/.282712/.086109$
& $+0.211$ \\
\bottomrule
\end{tabular}

\begin{tabular}{lcccccc}
\toprule
\multicolumn{7}{l}{\textit{(b) Proper-score RIV and clustered intervals}} \\
\addlinespace
Cond.
& NLL-RIV & NLL T-CI & NLL I-CI
& Brier-RIV & Brier T-CI & Brier I-CI \\
\midrule
A & $+0.057458$ & $[.042274,.068061]$ & $[.049179,.065846]$
  & $+0.021179$ & $[.016323,.024713]$ & $[.018218,.024208]$ \\
B & $+0.025668$ & $[.018102,.031932]$ & $[.019576,.031933]$
  & $+0.009458$ & $[.006925,.011580]$ & $[.007383,.011633]$ \\
C & $+0.000321$ & $[-.003013,.004209]$ & $[-.003893,.004408]$
  & $-0.000320$ & $[-.001069,.000574]$ & $[-.001370,.000788]$ \\
D & $-0.000903$ & $[-.004931,.003895]$ & $[-.004261,.002398]$
  & $-0.000172$ & $[-.001683,.001515]$ & $[-.001389,.001034]$ \\
\bottomrule
\end{tabular}
}
\caption{
Full LLaVA-1.5/VGA specification results on Full POPE. Panel (a) reports absolute out-of-fold performance. Panel (b) reports raw proper-score RIV with target-clustered (T-CI) and image-clustered (I-CI) $95\%$ confidence intervals. Accuracy RIV is in percentage points.
}
\label{tab:full_primary_results}
\end{table*}

\subsection{Full Specification Contrasts}
\label{app:spec_contrasts_full}

Table~\ref{tab:full_specification_contrasts} reports paired image-clustered contrasts for accuracy, NLL, and Brier RIV, including the $A-D$ contrast emphasized in the main text. In units of $10^{-3}$, the NLL contrasts are $A-B=+31.79$, $C-D=+1.22$, $A-C=+57.14$, $B-D=+26.57$, and an interaction of $+30.57$. These quantities quantify sensitivity to reference representation and transfer unit; they are not interpreted as an additive causal decomposition because the two specification axes interact.

\begin{table*}[tbp]
\centering
{
\small
\setlength{\tabcolsep}{4pt}
\begin{tabular}{lcccccc}
\toprule
Contrast
& Acc.\ diff. & Acc.\ 95\% CI
& NLL diff. & NLL 95\% CI
& Brier diff. & Brier 95\% CI \\
\midrule
$A-B$ & $+1.956$ & $[1.333,\,2.567]$
      & $+0.031790$ & $[0.024656,\,0.038590]$
      & $+0.011721$ & $[0.009359,\,0.014049]$ \\
$A-C$ & $+3.256$ & $[2.466,\,3.989]$
      & $+0.057137$ & $[0.048423,\,0.066108]$
      & $+0.021499$ & $[0.018490,\,0.024537]$ \\
$B-D$ & $+1.233$ & $[0.589,\,1.845]$
      & $+0.026571$ & $[0.019840,\,0.032983]$
      & $+0.009630$ & $[0.007284,\,0.011919]$ \\
$C-D$ & $-0.067$ & $[-0.623,\,0.567]$
      & $+0.001224$ & $[-0.003258,\,0.005654]$
      & $-0.000148$ & $[-0.001461,\,0.001214]$ \\
$A-D$ & $+3.189$ & $[2.467,\,3.911]$
      & $+0.058361$ & $[0.049549,\,0.066812]$
      & $+0.021351$ & $[0.018264,\,0.024408]$ \\
Interaction & $+2.022$ & $[1.110,\,2.889]$
      & $+0.030566$ & $[0.022377,\,0.038913]$
      & $+0.011868$ & $[0.009051,\,0.014620]$ \\
\bottomrule
\end{tabular}
}
\caption{
Paired image-clustered specification contrasts for LLaVA-1.5/VGA. Each row reports point estimates with $95\%$ confidence intervals. NLL and Brier differences are raw; accuracy differences are in percentage points.
}
\label{tab:full_specification_contrasts}
\end{table*}

Every contrast, including $A-D$, is formed by applying a common image-cluster bootstrap weight to the same source-image identifiers across all four specifications within each of the $2{,}000$ replicates, and then taking percentile limits of the recomputed difference. This is not equivalent to differencing two independently computed intervals: because the four condition-specific estimates are positively correlated across replicates, the paired interval is narrower than the naive endpoint difference would suggest, and it is the paired version that answers whether the specification change moves the estimate.

These quantities characterize specification sensitivity rather than an additive causal decomposition because the reference representation and evaluation unit interact.

\subsection{Repeated-Partition XGBoost Specification Contrast}
\label{app:xgb_repeated_partitions}

The main-paper robustness analysis repeats the LLaVA-1.5/VGA comparison under ten seed-matched fold assignments using the prespecified XGBoost predictor. Table~\ref{tab:repeated_split_summary} summarizes the resulting NLL-RIV distributions. The rows for Conditions A and D report empirical means, standard deviations, and seed-level 5th--95th percentile ranges. The contrast row is computed seed by seed.

\begin{table}[tbp]
\centering
{
\small
\setlength{\tabcolsep}{3.0pt}
\begin{tabular*}{\columnwidth}{@{\extracolsep{\fill}}lrrrr@{}}
\toprule
Quantity & Mean & SD & $q_{.05}$ & $q_{.95}$ \\
\midrule
Condition A & $+0.04934$ & $0.00642$ & $+0.04105$ & $+0.05723$ \\
Condition D & $+0.00175$ & $0.00154$ & $-0.00034$ & $+0.00380$ \\
Paired $A-D$ & $+0.04759$ & $0.00661$ & $+0.03975$ & $+0.05519$ \\
\bottomrule
\end{tabular*}
}
\caption{
Repeated-partition XGBoost specification contrast for LLaVA-1.5/VGA over ten seed-matched partitions, in raw NLL-RIV. The contrast is Condition A minus Condition D.
}
\label{tab:repeated_split_summary}
\end{table}

Condition A is positive in all ten reruns and exceeds Condition D in all ten matched comparisons. Mean Brier-RIV is $+0.01884$ under A and $+0.00063$ under D; mean accuracy-RIV is $+3.14$ and $-0.003$ percentage points, respectively. The identity candidate is selected in $0/50$ A folds and $8/50$ D folds.

The same XGBoost contrast appears for LLaVA-NeXT/VGA. NLL-RIV decreases from $+0.02471$ under Condition A (image-clustered 95\% CI $[+0.02044,+0.02913]$) to $+0.000646$ under Condition D ($[-0.000414,+0.001713]$). Thus, the XGBoost A-to-D contrast is not an artifact of one fold assignment and replicates on a second backbone. Appendix~\ref{app:expanded_grid} shows that it also survives a fourfold larger XGBoost grid.

This result does not imply predictor-family-independent attenuation. Appendix~\ref{app:predictor_family} shows that the large Condition-A estimate and the A--D ordering are not reproduced across the other evaluated predictor families. Nor does the unresolved Condition-D estimate establish exact zero.

\subsection{Expanded XGBoost Grid}
\label{app:expanded_grid}

To test whether the six-candidate XGBoost grid constrains Condition D,
we expand it to $24$ candidates (depth $\{1,2,3,4,6,10\}$ $\times$
learning rate $\{0.01,0.03,0.05,0.1\}$) and rerun Conditions A and D
over the same ten partitions, holding everything else fixed.
Table~\ref{tab:expanded_grid} reports the result. The $A-D$ contrast is
unchanged and Condition A exceeds Condition D in all ten partitions,
while Condition D falls from $+1.75$ to $+0.58$. A wider search
therefore does not uncover a Condition-D signal that the original grid
cut off.

\begin{table}[tbp]
\centering
{
\small
\setlength{\tabcolsep}{4pt}
\begin{tabular*}{\columnwidth}{@{\extracolsep{\fill}}lrrr@{}}
\toprule
Quantity & Cond.\ A & Cond.\ D & $A-D$ \\
\midrule
Mean NLL-RIV & $+49.04$ & $+0.58$ & $+48.46$ \\
SD & $7.07$ & $0.72$ & $7.26$ \\
Positive partitions & $10/10$ & $8/10$ & $10/10$ \\
\addlinespace
Six-candidate mean & $+49.34$ & $+1.75$ & $+47.59$ \\
\bottomrule
\end{tabular*}
}
\caption{
Expanded $24$-candidate XGBoost grid for LLaVA-1.5/VGA over ten
seed-matched partitions, in units of $10^{-3}$. The last row repeats
the six-candidate grid of Table~\ref{tab:repeated_split_summary}.
}
\label{tab:expanded_grid}
\end{table}

\subsection{Repeated-Partition Reference Sensitivity}
\label{app:reference_sensitivity}

We evaluate reference sensitivity under grouped Condition D using the same ten source-image partitions as the repeated XGBoost analysis. All three references use the same folds, XGBoost search space, identity-inclusive selection procedure, and evaluation metric.

Table~\ref{tab:reference_sensitivity_full} reports the seed-level distribution. Mean NLL-RIV is $+0.001748$ under the full declared reference, $+0.007121$ without CLIP, and $+0.004814$ under the raw-margin-plus-target reference. The no-CLIP and raw-margin-plus-target references exceed the full reference in all ten paired comparisons, with mean differences of $+0.005373$ and $+0.003066$, respectively.

A baseline-only reference keeps the margin, the target, and a global (target-agnostic) isotonic score fitted within each inner-training partition, and omits both CLIP and the target-specific isotonic score. On the canonical grouped partition it gives NLL-RIV $+2.90\times10^{-3}$ (image-clustered $95\%$ CI $[-1.82,+7.76]\times10^{-3}$), against $-0.90\times10^{-3}$ for the full reference on the same partition. It differs from the raw-margin-plus-target reference of Table~\ref{tab:reference_sensitivity_full}, which has no isotonic score.

These results establish repeated-partition reference sensitivity rather than a single-split anomaly. They should not be interpreted as isolating a unique CLIP contribution: the raw-margin-plus-target reference also removes the target-specific isotonic feature. More generally, the comparison shows that grouped residual value depends on the response-free control set used to define the incremental-value estimand.

\begin{table*}[tbp]
\centering
{
\small
\setlength{\tabcolsep}{5pt}
\begin{tabular}{lrrrr}
\toprule
Reference or contrast
& Mean NLL-RIV (SD)
& Seed 5--95\%
& Positive seeds
& Mean identity folds \\
\midrule
\multicolumn{5}{l}{\textit{Reference}} \\
Full & $+.001748\;(.001538)$ & $[-.000344,+.003800]$ & $8/10$ & $0.8/5$ \\
No CLIP & $+.007121\;(.001492)$ & $[+.005044,+.009058]$ & $10/10$ & $0/5$ \\
Raw margin + target & $+.004814\;(.001445)$ & $[+.002910,+.006981]$ & $10/10$ & $0/5$ \\
\addlinespace
\multicolumn{5}{l}{\textit{Paired contrast}} \\
No CLIP $-$ Full & $+.005373\;(.001477)$ & $[+.003750,+.007386]$ & $10/10$ & -- \\
Raw margin + target $-$ Full & $+.003066\;(.001559)$ & $[+.000861,+.005077]$ & $10/10$ & -- \\
\bottomrule
\end{tabular}
}
\caption{
Repeated-partition reference sensitivity for LLaVA-1.5/VGA under grouped Condition D with XGBoost, in raw NLL-RIV. All references share the same ten source-image partitions. The 5--95\% columns are empirical seed-level percentiles. Identity-fold counts are defined for references and not for the paired contrasts.
}
\label{tab:reference_sensitivity_full}
\end{table*}

\subsection{Predictor-Family Sensitivity}
\label{app:predictor_family}

We repeat Conditions A and D over the same ten partitions using regularized logistic regression, spline-logistic regression, a small MLP, and XGBoost. Within each family, response-free and response-aware predictors use matched folds, preprocessing, tuning procedures, and selection objectives. The complete candidate grids are given in Table~\ref{tab:predictor_grids}.

Table~\ref{tab:predictor_family} shows that the large Condition-A estimate is not invariant across predictor families. Logistic and spline-logistic predictors produce small positive values under both conditions, with Condition D exceeding A; for these two families the $A-D$ contrast therefore has the opposite sign to the XGBoost contrast. The MLP $A-D$ contrast has the same sign as XGBoost but is an order of magnitude smaller than its own seed-level standard deviation, so it is not distinguishable from zero. Only XGBoost produces a Condition-A estimate near $0.05$ (raw) and a large A-to-D decrease.

Accordingly, the repeated XGBoost attenuation should not be interpreted as a predictor-independent property of the response. Finite-sample RIV measures response value accessible to the selected predictor family under the declared reference and transfer protocol.

\subsection{Absolute-Loss Decomposition}
\label{app:loss_decomposition}

To determine whether the large XGBoost Condition-A RIV is caused by poor response-free fit or by response-aware improvement, we decompose each estimate into its mean $q_0$ and $q_1$ NLL.

As shown in Table~\ref{tab:absolute_nll}, the XGBoost Condition-A $q_0$ NLL is $0.224836$, lower than the corresponding response-free losses of the other evaluated predictors. The large RIV instead arises because adding the intervention response reduces NLL to $0.175501$. This unusually large $q_1$ improvement is not reproduced by the logistic, spline-logistic, or MLP predictors.

Conditions A and D use different splitting protocols. Their absolute NLL values should therefore not be interpreted as direct cross-condition comparisons of predictive performance. The decomposition is used only to identify whether each within-condition RIV arises from poor $q_0$ fit or improved $q_1$ fit.

\begin{table}[tbp]
\centering
{
\small
\setlength{\tabcolsep}{3.8pt}
\begin{tabular}{llrrr}
\toprule
Predictor & Cond. & $q_0$ NLL & $q_1$ NLL & NLL-RIV \\
\midrule
Logistic
& A & .261375 & .260939 & +.000437 \\
& D & .278473 & .276394 & +.002079 \\
Spline-logistic
& A & .245883 & .243554 & +.002329 \\
& D & .279470 & .275292 & +.004178 \\
MLP
& A & .249476 & .249159 & +.000316 \\
& D & .295500 & .295816 & $-$.000316 \\
XGBoost
& A & .224836 & .175501 & +.049335 \\
& D & .282291 & .280543 & +.001748 \\
\bottomrule
\end{tabular}
}
\caption{
Absolute-loss decomposition of predictor-family NLL-RIV, supporting Table~\ref{tab:predictor_family}; values are raw. Within each row, $\mathrm{NLL\text{-}RIV}=\mathcal{L}(q_0)-\mathcal{L}(q_1)$. The MLP has the highest response-free loss under both conditions; see the configuration caveat in Appendix~\ref{app:predictor_details}.
}
\label{tab:absolute_nll}
\end{table}

\subsection{Ranking-Metric Results}
\label{app:auroc_results}

The main text reports AUROC as a supplementary ranking summary. Table~\ref{tab:auroc_results} gives the six primary-specification pairs. Every interval includes zero, so the response does not measurably improve ranking discrimination under Condition D. This is consistent with the NLL and Brier results but is a separate statement: a response could in principle improve calibration without improving ranking, or the reverse.

Three properties of this metric qualify the table. First, AUROC is not an average of per-observation losses, so its interval cannot be obtained from the paired sample-level differences used elsewhere; we instead resample source images with replacement, recompute both AUROC values on each resample, and take percentile limits of their difference. Second, out-of-fold predictions are pooled across outer folds before computing AUROC, so the ranking comparison includes pairs of items scored by predictors fitted on different training partitions; small differences in probability scale across folds therefore enter the pooled statistic. Third, the identity candidate is selected in $14$ of $30$ outer folds, and those folds contribute exactly tied rankings, so the pooled contrast is driven by the remaining folds.

\begin{table}[tbp]
\centering
{
\small
\setlength{\tabcolsep}{1.5pt}
\begin{tabular*}{\columnwidth}{@{\extracolsep{\fill}}lrrrc@{}}
\toprule
Setting & $q_0$ & $q_1$ & RIV & Image 95\% CI \\
\midrule
LLaVA-1.5/VGA & $.949657$ & $.949428$ & $-0.229$ & $[-1.701,+1.120]$ \\
LLaVA-1.5/VAF & $.949684$ & $.949260$ & $-0.424$ & $[-0.891,+0.057]$ \\
LLaVA-NeXT/VGA & $.968519$ & $.968656$ & $+0.137$ & $[-0.194,+0.469]$ \\
LLaVA-NeXT/VAF & $.967324$ & $.967482$ & $+0.158$ & $[-0.509,+0.784]$ \\
Qwen/VGA & $.963927$ & $.963798$ & $-0.129$ & $[-0.436,+0.176]$ \\
Qwen/VAF & $.962225$ & $.962328$ & $+0.103$ & $[-0.823,+1.177]$ \\
\bottomrule
\end{tabular*}
}
\caption{
AUROC under the primary grouped Condition D. Absolute AUROC values are reported directly; AUROC-RIV and its interval are in units of $10^{-3}$. Intervals use $2{,}000$ image-cluster bootstrap resamples with seed $20260720$, recomputing both AUROC values within each resample. Every interval includes zero.
}
\label{tab:auroc_results}
\end{table}

The absolute AUROC values are high for every pair, between $0.949$ and $0.969$ for the response-free predictor alone. This is the ranking-metric counterpart of the motivating observation in the main text: baseline-side information, once calibrated and combined with the queried target, already orders items well, which leaves little room for the response to add ranking value.

For LLaVA-1.5/VAF the three metrics agree in direction. NLL-RIV is $-0.97$, the target-clustered Brier interval narrowly excludes zero in the negative direction, and AUROC-RIV is $-0.42$ with an interval that nearly excludes zero. Taken together these indicate a small consistent degradation rather than an absence of effect. We report this as the one pair where the evidence points slightly beyond ``no measurable value.''

\section{Full Cross-Backbone Results}
\label{app:full_cross_backbone_results}

Table~\ref{tab:full_cross_backbone_results} reports absolute out-of-fold performance and target- and image-clustered intervals for all six POPE backbone--intervention pairs under the primary Condition-D specification.

\begin{table*}[tbp]
\centering
{
\small
\setlength{\tabcolsep}{2.5pt}

\begin{tabular}{lcccccc}
\toprule
\multicolumn{7}{l}{\textit{(a) Absolute out-of-fold performance and accuracy RIV}} \\
\addlinespace
Setting & $q_0$: Acc./NLL/Br. & $q_1$: Acc./NLL/Br.
& Acc.\ RIV & Acc.\ T-CI & Acc.\ I-CI & Identity \\
\midrule
LLaVA-1.5/VGA
& $.8803/.281809/.085937$ & $.8824/.282712/.086109$
& $+0.211$ & $[-0.22,\,0.67]$ & $[-0.22,\,0.66]$ & $0/5$ \\
LLaVA-1.5/VAF
& $.8821/.281970/.086054$ & $.8811/.282943/.086397$
& $-0.100$ & $[-0.31,\,0.04]$ & $[-0.31,\,0.11]$ & $3/5$ \\
LLaVA-NeXT/VGA
& $.9114/.225043/.067285$ & $.9114/.224396/.067145$
& $+0.000$ & $[-0.06,\,0.05]$ & $[-0.09,\,0.10]$ & $4/5$ \\
LLaVA-NeXT/VAF
& $.9074/.229088/.068756$ & $.9060/.228825/.068818$
& $-0.144$ & $[-0.35,\,0.14]$ & $[-0.42,\,0.13]$ & $1/5$ \\
Qwen/VGA
& $.9088/.233068/.068282$ & $.9081/.233380/.068386$
& $-0.067$ & $[-0.16,\,0.00]$ & $[-0.19,\,0.03]$ & $4/5$ \\
Qwen/VAF
& $.9046/.238584/.070140$ & $.9034/.238598/.070403$
& $-0.111$ & $[-0.37,\,0.16]$ & $[-0.38,\,0.17]$ & $2/5$ \\
\bottomrule
\end{tabular}

\begin{tabular}{lcccccc}
\toprule
\multicolumn{7}{l}{\textit{(b) Proper-score RIV and clustered intervals}} \\
\addlinespace
Setting
& NLL-RIV & NLL T-CI & NLL I-CI
& Brier-RIV & Brier T-CI & Brier I-CI \\
\midrule
LLaVA-1.5/VGA
& $-0.000903$ & $[-.004931,.003895]$ & $[-.004261,.002398]$
& $-0.000172$ & $[-.001683,.001515]$ & $[-.001389,.001034]$ \\
LLaVA-1.5/VAF
& $-0.000973$ & $[-.002603,.000079]$ & $[-.002317,.000300]$
& $-0.000342$ & $[-.000815,-.000018]$ & $[-.000819,.000102]$ \\
LLaVA-NeXT/VGA
& $+0.000646$ & $[-.000602,.001939]$ & $[-.000414,.001713]$
& $+0.000140$ & $[-.000171,.000512]$ & $[-.000139,.000412]$ \\
LLaVA-NeXT/VAF
& $+0.000262$ & $[-.001786,.002831]$ & $[-.001865,.002564]$
& $-0.000062$ & $[-.000769,.000889]$ & $[-.000857,.000727]$ \\
Qwen/VGA
& $-0.000312$ & $[-.001636,.000924]$ & $[-.001413,.000772]$
& $-0.000105$ & $[-.000554,.000321]$ & $[-.000489,.000282]$ \\
Qwen/VAF
& $-0.000013$ & $[-.001817,.002375]$ & $[-.002013,.002149]$
& $-0.000262$ & $[-.000818,.000409]$ & $[-.000861,.000361]$ \\
\bottomrule
\end{tabular}
}
\caption{
Full declared reference Condition D results on POPE. Panel (a) reports absolute out-of-fold performance, accuracy RIV, and identity selection; panel (b) reports raw proper-score RIV. T-CI and I-CI denote target- and image-clustered $95\%$ confidence intervals. Accuracy RIV and its intervals are in percentage points.
}
\label{tab:full_cross_backbone_results}
\end{table*}

All primary image-clustered NLL intervals include zero, as do all target-clustered NLL intervals. The target-clustered Brier interval for LLaVA-1.5/VAF narrowly excludes zero in the negative direction ($\operatorname{RIV}_{\mathrm{Brier}}=-0.000342$, $95\%$ CI $[-0.000815,-0.000018]$), while the corresponding image-clustered interval includes zero. We therefore treat this as, at most, a small secondary degradation rather than evidence of positive intervention-response value; see also the ranking-metric result for the same pair in Appendix~\ref{app:auroc_results}.

\section{Outer-Fold Selection Record}
\label{app:outer_fold_record}

The identity candidate is selected in $14$ of the $30$ outer folds. A response-aware candidate is selected in the remaining $16$ folds, but only $7$ of these selections produce positive outer-fold NLL-RIV. Across the $16$ response-aware selections, the mean inner-fold gain is $+0.001551$, whereas the mean outer-fold NLL-RIV is $-0.000404$.

Table~\ref{tab:outer_fold_record} reports the complete fold-level selection record. All selected configurations use depth $3$. All but one use learning rate $0.05$; LLaVA-1.5/VGA fold 0 selects learning rate $0.1$ for $q_1$.

\begin{table}[!htbp]
\centering
{
\small
\setlength{\tabcolsep}{2.4pt}
\begin{tabular*}{\columnwidth}{@{\extracolsep{\fill}}crrrrr@{}}
\toprule
Fold & $q_0$ & $q_1$ & Inner gain & Outer RIV & Id. \\
\midrule
\multicolumn{6}{l}{\textit{LLaVA-1.5/VGA}} \\
0 & $3/.05$ & $3/.10$ & $+0.002101$ & $-0.003959$ & No \\
1 & $3/.05$ & $3/.05$ & $+0.005264$ & $-0.002810$ & No \\
2 & $3/.05$ & $3/.05$ & $+0.000326$ & $-0.001127$ & No \\
3 & $3/.05$ & $3/.05$ & $+0.003506$ & $+0.000603$ & No \\
4 & $3/.05$ & $3/.05$ & $+0.002181$ & $+0.002776$ & No \\
\addlinespace
\multicolumn{6}{l}{\textit{LLaVA-1.5/VAF}} \\
0 & $3/.05$ & $3/.05$ & $-0.002562$ & $0$ & Yes \\
1 & $3/.05$ & $3/.05$ & $+0.000643$ & $-0.004310$ & No \\
2 & $3/.05$ & $3/.05$ & $-0.001938$ & $0$ & Yes \\
3 & $3/.05$ & $3/.05$ & $+0.001063$ & $-0.000555$ & No \\
4 & $3/.05$ & $3/.05$ & $-0.001306$ & $0$ & Yes \\
\addlinespace
\multicolumn{6}{l}{\textit{LLaVA-NeXT/VGA}} \\
0 & $3/.05$ & $3/.05$ & $-0.000851$ & $0$ & Yes \\
1 & $3/.05$ & $3/.05$ & $-0.001201$ & $0$ & Yes \\
2 & $3/.05$ & $3/.05$ & $+0.000287$ & $+0.003232$ & No \\
3 & $3/.05$ & $3/.05$ & $-0.000827$ & $0$ & Yes \\
4 & $3/.05$ & $3/.05$ & $-0.002077$ & $0$ & Yes \\
\addlinespace
\multicolumn{6}{l}{\textit{LLaVA-NeXT/VAF}} \\
0 & $3/.05$ & $3/.05$ & $+0.000090$ & $-0.001890$ & No \\
1 & $3/.05$ & $3/.05$ & $+0.000743$ & $-0.000645$ & No \\
2 & $3/.05$ & $3/.05$ & $-0.002240$ & $0$ & Yes \\
3 & $3/.05$ & $3/.05$ & $+0.002460$ & $+0.003023$ & No \\
4 & $3/.05$ & $3/.05$ & $+0.000476$ & $+0.000825$ & No \\
\addlinespace
\multicolumn{6}{l}{\textit{Qwen/VGA}} \\
0 & $3/.05$ & $3/.05$ & $-0.002387$ & $0$ & Yes \\
1 & $3/.05$ & $3/.05$ & $-0.000403$ & $0$ & Yes \\
2 & $3/.05$ & $3/.05$ & $-0.000014$ & $0$ & Yes \\
3 & $3/.05$ & $3/.05$ & $+0.000357$ & $-0.001559$ & No \\
4 & $3/.05$ & $3/.05$ & $-0.000372$ & $0$ & Yes \\
\addlinespace
\multicolumn{6}{l}{\textit{Qwen/VAF}} \\
0 & $3/.05$ & $3/.05$ & $-0.001102$ & $0$ & Yes \\
1 & $3/.05$ & $3/.05$ & $+0.000565$ & $+0.000589$ & No \\
2 & $3/.05$ & $3/.05$ & $-0.001682$ & $0$ & Yes \\
3 & $3/.05$ & $3/.05$ & $+0.001221$ & $+0.000588$ & No \\
4 & $3/.05$ & $3/.05$ & $+0.003526$ & $-0.001245$ & No \\
\bottomrule
\end{tabular*}
}
\caption{
Outer-fold selection record under primary Condition D. Configurations are depth/learning rate. Inner gain and outer RIV are $\mathcal{L}(q_0)-\mathcal{L}(q_1)$. Id.\ denotes selection of the response-free identity candidate. Folds selecting the identity contribute exactly zero by construction, so the fold-level RIV distribution has a point mass at zero.
}
\label{tab:outer_fold_record}
\end{table}

\section{Additional Interventions and Scale}
\label{app:breadth}

Table~\ref{tab:breadth_full} expands Table~\ref{tab:breadth} with both
conditions, absolute losses, target-clustered intervals, and secondary
metrics. All four rows use Full POPE ($n=9{,}000$) with the declared
reference and protocol of the main evaluation; LLaVA-1.5-7B is the
backbone except for the 13B row. Implementation details are in
Appendix~\ref{app:impl_code}.

\begin{table*}[tbp]
\centering
{
\small
\setlength{\tabcolsep}{4pt}
\begin{tabular}{llrrrccrrc}
\toprule
Intervention & Cond.
& $q_0$ NLL & $q_1$ NLL & NLL-RIV & I-CI & T-CI
& Brier-RIV & Acc.\ RIV & Id. \\
\midrule
PAI & A & $.22100$ & $.18900$ & $+32.00$ & $[+26.39,+37.42]$ & $[+21.17,+39.37]$ & $+11.91$ & $+2.03$ & $0/5$ \\
    & D & $.28473$ & $.28518$ & $-0.46$  & $[-1.90,+1.02]$   & $[-1.94,+0.96]$   & $+0.08$  & $+0.07$ & $4/5$ \\
\addlinespace
M3ID & A & $.21812$ & $.17346$ & $+44.67$ & $[+38.28,+50.80]$ & $[+32.79,+54.40]$ & $+16.08$ & $+2.74$ & $0/5$ \\
     & D & $.28343$ & $.28322$ & $+0.20$  & $[-2.82,+3.11]$   & $[-3.17,+3.35]$   & $+0.17$  & $-0.13$ & $1/5$ \\
\addlinespace
VCD & A & $.21680$ & $.21680$ & $0.00$  & $[0,0]$           & $[0,0]$           & $0.00$  & $0.00$  & $5/5$ \\
    & D & $.28001$ & $.28004$ & $-0.03$ & $[-1.19,+1.17]$   & $[-1.26,+1.43]$   & $-0.08$ & $+0.04$ & $2/5$ \\
\addlinespace
VGA (13B) & A & $.21633$ & $.17669$ & $+39.64$ & $[+33.02,+46.10]$ & $[+26.72,+48.97]$ & $+14.86$ & $+2.37$ & $0/5$ \\
          & D & $.27582$ & $.27639$ & $-0.57$  & $[-2.83,+1.71]$   & $[-2.85,+1.79]$   & $-0.02$  & $+0.12$ & $3/5$ \\
\bottomrule
\end{tabular}
}
\caption{
Additional interventions and scale on Full POPE under compressed
question-level Condition A and declared image-grouped Condition D.
NLL-RIV, its image- and target-clustered $95\%$ intervals (I-CI, T-CI),
and Brier-RIV are in units of $10^{-3}$; accuracy RIV is in percentage
points; absolute NLLs are in nats. Id.\ counts outer folds selecting
the identity candidate. Under Condition A, VCD selects the identity in
every fold, so its paired difference is identically zero.
}
\label{tab:breadth_full}
\end{table*}

Every Condition-A estimate except VCD is large and every Condition-D
interval includes zero, which is the POPE pattern of
Table~\ref{tab:pope_specification} on three further mechanisms and a
larger backbone. The Condition-D $q_0$ losses lie between $.2758$ and
$.2847$, close to the canonical LLaVA-1.5 value of $.2818$, so none of
these rows rests on an unusually weak response-free predictor.

\subsection{Policy Accuracy and RIV for All Pairs}
\label{app:acc_riv_data}

Table~\ref{tab:acc_riv_data} lists the values plotted in
Figure~\ref{fig:acc_riv}. Accuracies are first-token accuracies from
the baseline and intervened margins of the same runner, so they can
differ slightly from accuracies obtained by parsing generated answers
(Appendix~\ref{app:table1}).

\begin{table}[tbp]
\centering
{
\small
\setlength{\tabcolsep}{1.5pt}
\begin{tabular*}{\columnwidth}{@{\extracolsep{\fill}}lrrrrc@{}}
\toprule
Pair & Base & Int. & $\Delta$ & RIV & $95\%$ CI \\
\midrule
\multicolumn{6}{l}{\textit{POPE}} \\
LLaVA-1.5/VGA & $84.64$ & $86.60$ & $+1.96$ & $-0.90$ & $[-4.26,+2.40]$ \\
LLaVA-1.5/VAF & $84.63$ & $83.01$ & $-1.62$ & $-0.97$ & $[-2.32,+0.30]$ \\
NeXT/VGA      & $89.76$ & $89.64$ & $-0.11$ & $+0.65$ & $[-0.41,+1.71]$ \\
NeXT/VAF      & $82.54$ & $80.59$ & $-1.96$ & $+0.26$ & $[-1.86,+2.56]$ \\
Qwen/VGA      & $84.11$ & $83.58$ & $-0.53$ & $-0.31$ & $[-1.41,+0.77]$ \\
Qwen/VAF      & $83.68$ & $85.09$ & $+1.41$ & $-0.01$ & $[-2.01,+2.15]$ \\
PAI           & $84.86$ & $84.37$ & $-0.49$ & $-0.46$ & $[-1.90,+1.02]$ \\
M3ID          & $84.61$ & $84.97$ & $+0.36$ & $+0.20$ & $[-2.82,+3.11]$ \\
VCD           & $85.40$ & $85.46$ & $+0.06$ & $-0.03$ & $[-1.19,+1.17]$ \\
VGA (13B)     & $83.71$ & $86.81$ & $+3.10$ & $-0.57$ & $[-2.83,+1.71]$ \\
\addlinespace
\multicolumn{6}{l}{\textit{AMBER}} \\
LLaVA-1.5/VGA & $72.02$ & $76.36$ & $+4.34$ & $+31.75$ & $[+27.62,+35.93]$ \\
LLaVA-1.5/VAF & $72.02$ & $68.75$ & $-3.27$ & $+45.84$ & $[+40.12,+51.22]$ \\
Qwen/VGA      & $84.28$ & $84.26$ & $-0.02$ & $0.00$   & $[0,0]$ \\
Qwen/VAF      & $83.36$ & $82.28$ & $-1.08$ & $+15.20$ & $[+11.84,+18.68]$ \\
\bottomrule
\end{tabular*}
}
\caption{
Data of Figure~\ref{fig:acc_riv}: first-token accuracy of each
baseline and intervened runner (\%), its change $\Delta$ (percentage
points), and Condition-D NLL-RIV with its image-clustered $95\%$
interval (units of $10^{-3}$). Rows sharing a backbone can use
different runners, so baselines are compared only within a row.
}
\label{tab:acc_riv_data}
\end{table}

\section{Finite-Sample Diagnostics}
\label{app:finite_sample}

\subsection{Fixed-Procedure Diagnostic Setup}
\label{app:fixed_procedure_setup}

The following experiments characterize finite-sample behavior of a fixed matched response-free and response-aware XGBoost procedure. Within each replicate, the fixed predictors and supervised preprocessing are refitted on source-image-grouped training partitions and evaluated on held-out source images. Hyperparameter selection and the response-free identity option are not included unless stated otherwise.

These experiments are therefore diagnostics of the fixed predictor rather
than calibration of the complete evaluation pipeline. A separate full-pipeline exact-null experiment is reported in Appendix~\ref{app:exact_null_simulation}.

\subsection{Exact Conditional-Null Data-Generating Process}
\label{app:null_dgp}

Let $g$ index source-image groups, $i$ index items, and $t_i$ the queried target of item $i$. The implemented generator is
\begin{equation}
\begin{aligned}
g_i &\in \{1,\ldots,250\},
\quad
t_i \sim \operatorname{Unif}\{1,\ldots,83\},\\
a_g &\sim \mathcal N(0,0.55^2),
\quad
u_t \sim \mathcal N(0,0.65^2),\\
C_i &= 0.55\,u_{t_i} + \varepsilon^C_i,
\quad
\varepsilon^C_i \sim \mathcal N(0,1),\\
m_i &= 0.95\,u_{t_i} + 0.50\,C_i + a_{g_i} + \varepsilon^m_i,\\
\varepsilon^m_i &\sim \mathcal N(0,1.15^2),\\
\eta_i &= -0.15 + 0.95\,m_i + 0.32\,u_{t_i}\\
&\quad + 0.18\,C_i + a_{g_i} + 0.22\sin(1.3\,m_i)\\
&\quad - 0.10\,m_i^2 + 0.12\,m_i C_i,\\
\begin{pmatrix} V_i^{Y} \\ V_i^{\rho} \end{pmatrix}
&\sim
\mathcal N\!\left(
0,
\begin{bmatrix}
1 & \kappa h_i\\
\kappa h_i & 1
\end{bmatrix}
\right),\\
Y_i &\sim
\operatorname{Bernoulli}\bigl(\operatorname{expit}(\eta_i + V_i^{Y})\bigr),\\
\rho_i &= b_{g_i} + 1.25\,V_i^{\rho} + \varepsilon^{\rho}_i,\\
b_g &\sim \mathcal N(0,0.30^2),
\quad
\varepsilon^{\rho}_i \sim \mathcal N(0,1).
\end{aligned}
\label{eq:implemented_exact_null_dgp}
\end{equation}
The response-free state is $Z_i=(m_i, s_{\mathrm{iso},i}, \operatorname{onehot}(t_i), C_i)$, matching the declared reference of the real evaluation, with $C$ playing the role of the CLIP compatibility feature. Integrating out $V^{Y}$ and writing the two response noise terms as one, the generator has the grouped latent-Gaussian form
\begin{equation}
Y_i \mid Z_i \sim \operatorname{Bernoulli}\bigl(\tilde\sigma(\eta_i)\bigr),
\qquad
\rho^{(0)}_i = b_{g_i} + \tau_0\,\tilde\varepsilon_i,
\end{equation}
with $\tau_0=(1.25^2+1)^{1/2}$ and $\tilde\varepsilon_i\sim\mathcal N(0,1)$; the main text refers to this form.

Under the exact null we set $\kappa=0$, so $V^{Y}\perp V^{\rho}$ and hence
\begin{equation}
    Y \perp \rho \mid Z .
\end{equation}
The group effects $a_g$ and $b_g$ are drawn independently, so the shared source-image structure induces dependence between $Y$ and $\rho$ only through $Z$, which contains $m$ and therefore $a_g$'s contribution to the margin; conditioning on $Z$ removes it. The label logit $\eta$ contains a nonlinear and interacting function of $(m, C, u_t, a_g)$, so the null is not one in which a linear response-free predictor is trivially optimal.

The function $h_i$ enters only through $\kappa h_i$ and therefore has no effect when $\kappa=0$. It is used in the power experiments of Appendices~\ref{app:power_results} and~\ref{app:power_full}, where the linear channel takes $h_i=1$ and the context-dependent channel takes
\begin{equation}
    h_i = \operatorname{expit}(0.75\,m_i - 0.35\,C_i).
\end{equation}

Table~\ref{tab:null_dgp} lists the complete configuration.

\begin{table}[tbp]
\centering
{
\small
\setlength{\tabcolsep}{3pt}
\begin{tabular}{@{}lp{1.85in}@{}}
\toprule
Component & Exact-null specification \\
\midrule
Replicates & $300$ \\
Groups / items & $250$ images; $18$/image; $n=4{,}500$ \\
Targets & $83$, uniform assignment \\
Image effect $a_g$ & $\mathcal N(0,0.55^2)$ \\
Target effect $u_t$ & $\mathcal N(0,0.65^2)$ \\
CLIP-like covariate $C$ & $0.55\,u_t+\mathcal N(0,1)$ \\
Baseline margin $m$ & $0.95\,u_t+0.50\,C+a_g+\mathcal N(0,1.15^2)$ \\
Label logit $\eta$ & Equation~\ref{eq:implemented_exact_null_dgp} \\
Label latent coeff. & $\beta=1$ \\
Response latent coeff. & $\gamma=1.25$ \\
Response group SD & $0.30$ \\
Response idiosyncratic SD & $1$ \\
Null parameter & $\kappa=0$ \\
Folds & grouped outer $5$ / inner $4$ \\
Auditor grid & depth $\{3,6,10\}\times$ lr $\{.05,.10\}$ \\
Inference & $500$ image-cluster bootstrap resamples \\
\bottomrule
\end{tabular}
}
\caption{
Configuration of the exact conditional-null generator. The simulated design uses $250$ source-image groups against the $500$ of Full POPE, so the fixed-predictor grid of Appendix~\ref{app:power_results} is obtained at half the real sample size. Appendix~\ref{app:power_full} repeats the analysis at the POPE size with the full pipeline.
}
\label{tab:null_dgp}
\end{table}

\subsection{Exact Conditional-Null Calibration and Full-Pipeline Validation}
\label{app:exact_null_simulation}

For an empirical rejection rate $\widehat p$ based on $R$ independently generated datasets, the Monte Carlo standard error is
\begin{equation}
    \operatorname{MCSE}(\widehat p)
    =
    \sqrt{
        \frac{\widehat p(1-\widehat p)}{R}
    }.
\label{eq:simulation_mcse}
\end{equation}
A replicate rejects when the lower endpoint of the one-sided image-clustered NLL-RIV interval is above zero.

We run the null construction under two procedures. The first uses the fixed matched predictor of the preceding subsection, with no hyperparameter or identity selection. The second reruns the complete identity-inclusive pipeline in every replicate: five grouped outer folds, four grouped inner folds, foldwise isotonic preprocessing, selection over the six XGBoost configurations, response-free identity selection, outer refitting, and source-image-clustered inference. Both procedures use $500$ image-cluster bootstrap resamples per simulated dataset. Table~\ref{tab:exact_null_results} reports both.

\begin{table}[tbp]
\centering
{
\small
\setlength{\tabcolsep}{4pt}
\begin{tabular*}{\columnwidth}{@{\extracolsep{\fill}}lrr@{}}
\toprule
Quantity & Fixed $q_1$ & Full pipeline \\
\midrule
Replicates & $300$ & $300$ \\
Positive rejections & $2/300$ & $0/300$ \\
Type-I & $0.67\%$ & $0\%$ \\
MCSE & $0.47\%$ & -- \\
\addlinespace
Mean NLL-RIV & $-0.001205$ & $-0.000194$ \\
SD & $0.001367$ & $0.000493$ \\
$q_{.05}$ & $-0.003394$ & $-0.001145$ \\
$q_{.50}$ & $-0.001244$ & $0.000000$ \\
$q_{.95}$ & $+0.000990$ & $+0.000231$ \\
\addlinespace
Mean Brier-RIV & $-0.000436$ & -- \\
Mean accuracy-RIV & $-0.000679$ & -- \\
Identity selection & not available & $90.33\%$ \\
\bottomrule
\end{tabular*}
}
\caption{
Exact conditional-null behavior under the latent-Gaussian DGP ($\kappa=0$) for two procedures. The fixed response-aware predictor is always fitted and performs no hyperparameter or identity selection; the full pipeline reruns all preprocessing, model selection, identity selection, fitting, and grouped evaluation in each replicate. Each replicate uses $500$ image-cluster bootstrap resamples, and Type-I is the fraction of replicates whose one-sided $95\%$ image-clustered NLL-RIV interval lies above zero (lower endpoint at the 5th bootstrap percentile). NLL-RIV is raw. The two columns use different selection rules and are reported side by side rather than pooled.
}
\label{tab:exact_null_results}
\end{table}

Under the fixed predictor the observed rejection rate is below the nominal level and the mean NLL-RIV is negative, so this experiment indicates conservative, negatively biased behavior under the tested exact null rather than nominal calibration.

Under the full pipeline no replicate rejects the null in the positive direction. This should not be interpreted as proof of zero Type-I error: with a finite number of replicates, the absence of observed rejection still permits a small nonzero population rejection probability. The experiment instead provides direct evidence that the complete nested selection procedure does not exhibit detectable positive selection bias under the tested null.

The median of the full-pipeline null distribution is exactly zero because identity selection is available in this experiment and is chosen in the majority of replicates. The point mass at zero both shrinks the distribution toward the origin and narrows the bootstrap dispersion relative to the fixed-predictor column. This is a property of the estimator we adopt deliberately, and it is the reason the two experiments are reported as separate procedures rather than pooled.

\subsection{Conditional-Signal Power}
\label{app:power_results}

The power experiments start from the same null response $\rho^{(0)}$ and inject one of two prespecified label-aligned channels. The linear channel is
\begin{equation}
    \rho^{(\alpha)}
    =
    \rho^{(0)}
    +
    \alpha(2Y-1),
\label{eq:linear_power_channel}
\end{equation}
and the context-dependent channel is
\begin{equation}
    \rho^{(\alpha)}
    =
    \rho^{(0)}
    +
    \alpha h(Z)(2Y-1),
\label{eq:context_power_channel}
\end{equation}
where $h(Z)$ is fixed before simulation as given in Appendix~\ref{app:null_dgp}. These synthetic channels are sensitivity probes, not models of a specific intervention mechanism. This subsection reports the finer grid of the fixed-predictor procedure at $n=4{,}500$; the full-pipeline runs at the POPE size that the main text reports are in Appendix~\ref{app:power_full}.

Signal strengths target oracle or flexible-oracle NLL-RIV values in
\[
    \{0,\;0.001,\;0.0025,\;0.005,\;0.010\}.
\]
The achieved oracle value is reported because finite simulation and effect calibration need not reproduce the target exactly. Power is the fraction of replicates whose one-sided image-clustered NLL-RIV interval excludes zero. Table~\ref{tab:power_results} reports the full grid.

\begin{table}[tbp]
\centering
{
\small
\setlength{\tabcolsep}{3pt}
\begin{tabular*}{\columnwidth}{@{\extracolsep{\fill}}rrrrrr@{}}
\toprule
Target & Achieved & Reps. & Emp.\ RIV & Power & MCSE \\
\midrule
\multicolumn{6}{l}{\textit{Zero signal (shared across channels)}} \\
$0$ & -- & $300$ & $-0.001205$ & $0.67\%$ & $0.47\%$ \\
\addlinespace
\multicolumn{6}{l}{\textit{Linear conditional channel}} \\
$0.0010$ & $0.00109$ & $200$ & $-0.00034$ & $5\%$ & $2.18\%$ \\
$0.0025$ & $0.00262$ & $200$ & $+0.00104$ & $17\%$ & $3.76\%$ \\
$0.0050$ & $0.00515$ & $200$ & $+0.00331$ & $52\%$ & $5.00\%$ \\
$0.0100$ & $0.01018$ & $200$ & $+0.00777$ & $92\%$ & $2.71\%$ \\
\addlinespace
\multicolumn{6}{l}{\textit{Context-dependent conditional channel}} \\
$0.0010$ & $0.00112$ & $200$ & $-0.00019$ & $6\%$ & $2.37\%$ \\
$0.0025$ & $0.00267$ & $200$ & $+0.00116$ & $17\%$ & $3.76\%$ \\
$0.0050$ & $0.00520$ & $200$ & $+0.00343$ & $58\%$ & $4.94\%$ \\
$0.0100$ & $0.01008$ & $200$ & $+0.00767$ & $94\%$ & $2.37\%$ \\
\bottomrule
\end{tabular*}
}
\caption{
Conditional-signal power of the fixed evaluation procedure. MCSE is the Monte Carlo standard error of the power estimate. Every row uses the fixed response-aware predictor with no hyperparameter or identity selection. The zero-signal row is the shared latent exact-null calibration ($\kappa=0$) and is common to both channels.
}
\label{tab:power_results}
\end{table}

The lowest tested achieved effects with at least $80\%$ empirical power are $+0.01018$ for the linear channel ($184/200$ replicates) and $+0.01008$ for the context-dependent channel ($188/200$). These are tested-grid resolution summaries rather than interpolated or universal detection thresholds. In particular, these experiments support distinguishing the original $0.05$-scale Condition-A attribution from substantially smaller effects, but they do not provide sufficient resolution to distinguish exact zero from effects at the $10^{-3}$ scale observed under the primary POPE specification.

Two qualifications apply. The simulated design uses $250$ source-image groups against the $500$ of Full POPE (Table~\ref{tab:null_dgp}), and the grid uses the fixed-predictor procedure without identity-inclusive selection. Appendix~\ref{app:power_full} removes both limitations.

\subsection{Full-Pipeline Power at the POPE Sample Size}
\label{app:power_full}

The main text reports power for the complete identity-inclusive
pipeline at the size of Full POPE. Each replicate generates $500$
source-image groups ($n=9{,}000$) from the generator of
Appendix~\ref{app:null_dgp}, injects the linear or context-dependent
channel at oracle NLL-RIV $2.5$ or $5$ (units of $10^{-3}$), and reruns
grouped nested folds, foldwise isotonic preprocessing, hyperparameter
and identity selection, outer refitting, and image- and
target-clustered inference. Each cell has $100$ replicates.
Table~\ref{tab:power_full} reports the result.

\begin{table}[tbp]
\centering
{
\small
\setlength{\tabcolsep}{2.5pt}
\begin{tabular*}{\columnwidth}{@{\extracolsep{\fill}}lrrrrrr@{}}
\toprule
Channel & Oracle & Est.\ (SD) & $q_{.05}$ & Pow.\ I & Pow.\ T & Id. \\
\midrule
Linear  & $2.50$ & $1.12\;(1.29)$ & $-0.71$ & $35\%$ & $38\%$ & $28.0\%$ \\
Context & $2.53$ & $1.06\;(1.29)$ & $-0.80$ & $37\%$ & $34\%$ & $28.6\%$ \\
\addlinespace
Linear  & $4.99$ & $3.67\;(1.54)$ & $+1.18$ & $87\%$ & $90\%$ & $3.8\%$ \\
Context & $5.03$ & $3.73\;(1.48)$ & $+1.34$ & $92\%$ & $94\%$ & $2.8\%$ \\
\bottomrule
\end{tabular*}
}
\caption{
Full-pipeline power at the POPE size ($500$ groups, $n=9{,}000$, $100$
replicates per row), in units of $10^{-3}$. Oracle is the achieved
injected NLL-RIV; Est.\ is the mean estimate with its replicate SD and
$q_{.05}$ its 5th percentile; Pow.\ I and Pow.\ T are the fractions of
replicates whose one-sided image- or target-clustered interval lies
above zero; Id.\ is the identity-selection rate over outer folds.
}
\label{tab:power_full}
\end{table}

An oracle value of $5$, about a tenth of the Condition-A estimate, is
detected in $87$--$92\%$ of replicates, while $2.5$ is detected in about
a third. Estimates are attenuated toward zero, to about $3.7$ at an
oracle of $5$ and $1.1$ at $2.5$, so observed estimates should be
compared with observed estimates rather than with oracle values.
Identity selection falls from $90.33\%$ of outer folds under the exact
null (Table~\ref{tab:exact_null_results}) to about $28\%$ at $2.5$ and
below $4\%$ at $5$: the identity option rarely masks signals of $5$ or
more. A fixed-predictor run with the same design at oracle $10$
rejects in $100$ of $100$ replicates for each channel, with mean
estimates of $+8.35$ (linear) and $+8.32$ (context).

The primary POPE estimates lie between $-0.97$ and $+0.65$ with
conditional upper bounds of at most $+2.56$. The procedure would
usually have detected a value of $5$, so the data exclude
Condition-A-scale value at the primary specification, but they do not
distinguish exact zero from values near $2.5$.

\section{Real-Covariate False-Attribution Stress Tests}
\label{app:real_covariate_stress}

The real-covariate experiments retain the observed POPE labels, declared reference features, source-image groups, and group-size structure while replacing the observed intervention response with a controlled synthetic response. The completed experiments use the same fixed-predictor procedure as the validation study and report mean NLL-RIV over 20 replicates.

Table~\ref{tab:full_real_covariate_stress} reports the completed stress test, which comprises three noise controls and five baseline- or target-derived response families. The latter can exhibit apparent predictive value relative to a compressed reference despite lacking a corresponding intervention-specific interpretation. Because the observed benchmark may retain contextual structure not fully represented by the declared covariates, these experiments are false-attribution stress tests rather than exact Type-I calibration.

\begin{table}[tbp]
\centering
{
\small
\setlength{\tabcolsep}{2.6pt}
\begin{tabular*}{\columnwidth}{@{\extracolsep{\fill}}lcrr@{}}
\toprule
Response family & Cond.\ A & \multicolumn{2}{c}{Condition D} \\
\cmidrule(l){3-4}
& Mean & Mean & SD \\
\midrule
IID noise & $-0.001860$ & $-0.000089$ & $0.000397$ \\
Heteroskedastic noise & $-0.002093$ & $-0.000109$ & $0.000487$ \\
Image-correlated noise & $-0.001590$ & $-0.000136$ & $0.000606$ \\
Baseline affine & $+0.005918$ & $-0.000521$ & $0.001498$ \\
Baseline-only nonlinear & $+0.006400$ & $-0.000973$ & $0.001202$ \\
Target affine & $+0.004759$ & $-0.000539$ & $0.000775$ \\
Target-conditioned transform & $+0.001439$ & $-0.001493$ & $0.000711$ \\
Target spline & $+0.002965$ & $-0.000931$ & $0.000782$ \\
\bottomrule
\end{tabular*}
}
\caption{
Real-covariate false-attribution stress tests in the primary LLaVA-1.5/VGA setting. Values are mean NLL-RIV over 20 replicates, with the replicate-level standard deviation of the Condition-D estimate. Condition A is compressed/question-level; Condition D is margin-preserving/source-image-grouped. Rescaled to units of $10^{-3}$ for comparison with the main-paper tables, the Condition-D means lie between $-1.5$ and $-0.1$ and therefore fall inside the fixed-procedure exact-null distribution of Table~\ref{tab:exact_null_results} (mean $-1.205$, 5th--95th percentiles $[-3.394,+0.990]$); they are consistent with the negative bias this procedure exhibits under a known null rather than with a detected degradation. The experiments use fixed predictors without hyperparameter or identity selection.
}
\label{tab:full_real_covariate_stress}
\end{table}

The three noise controls yield small negative mean NLL-RIV under both conditions. In contrast, all five baseline- or target-derived responses yield positive apparent value under Condition A but negative mean value under Condition D. Thus, the attenuation is not specific to a single synthetic transform. These stress tests use fixed predictors and should not be interpreted as calibration of the complete identity-inclusive pipeline.

\section{AMBER Boundary-Condition Results}
\label{app:amber_results}

\subsection{Grouped AMBER Evaluation}
\label{app:amber_grouped}

For AMBER, items sharing a source image are assigned to the same transfer group. The discriminative split comprises $14{,}216$ items over $1{,}004$ source images (Table~\ref{tab:dataset_structure}), so the image clusters are more numerous and less uniform than POPE's. Condition A uses the compressed question-level specification, whereas Condition D uses the full declared reference with source-image-grouped nested evaluation.

We restricted the AMBER study to model--intervention pairs for which we obtained complete paired AMBER margin extractions under validated VGA and VAF runners; a corresponding paired LLaVA-NeXT/AMBER extraction was not available, so we do not report that setting. The AMBER results are consequently a boundary condition established on four pairs rather than a matched replication of the six-pair POPE analysis.

Table~\ref{tab:amber_full_results} reports both conditions with target- and image-clustered intervals, absolute out-of-fold losses, secondary proper scores, accuracy RIV, identity selection counts, and the raw policy accuracies against which grouped response value should be read.

\begin{table*}[tbp]
\centering
{
\small
\setlength{\tabcolsep}{4pt}

\begin{tabular}{lcccccc}
\toprule
\multicolumn{7}{l}{\textit{(a) NLL-RIV under both conditions}} \\
\addlinespace
Setting
& Cond.\ A & Cond.\ A I-CI & Cond.\ A T-CI
& Cond.\ D & Cond.\ D I-CI & Cond.\ D T-CI \\
\midrule
LLaVA-1.5/VGA
& $+17.535$ & $[+14.456,+20.788]$ & $[+8.763,+26.445]$
& $+31.753$ & $[+27.623,+35.929]$ & $[+18.684,+44.802]$ \\
LLaVA-1.5/VAF
& $+40.375$ & $[+35.933,+44.615]$ & $[+23.637,+59.099]$
& $+45.837$ & $[+40.118,+51.223]$ & $[+28.024,+65.133]$ \\
Qwen/VGA
& $+0.034$ & $[-0.591,+0.699]$ & $[-0.581,+0.643]$
& $0.000$ & $[0,0]$ & $[0,0]$ \\
Qwen/VAF
& $+16.141$ & $[+13.019,+19.481]$ & $[+8.271,+24.112]$
& $+15.201$ & $[+11.843,+18.677]$ & $[+6.811,+23.195]$ \\
\bottomrule
\end{tabular}

\begin{tabular}{lrrrrrrrrrr}
\toprule
\multicolumn{11}{l}{\textit{(b) Condition D: absolute losses, secondary metrics, and raw policy accuracy}} \\
\addlinespace
Setting
& $q_0$ NLL & $q_1$ NLL & $q_0$ Br. & $q_1$ Br.
& Brier-RIV & Acc.-RIV & Id.
& Baseline & Interv. & $\Delta$ policy \\
\midrule
LLaVA-1.5/VGA & $.37451$ & $.34276$ & $.12165$ & $.10923$
& $+12.424$ & $+2.202$ & $0/5$ & $72.02$ & $76.36$ & $+4.34$ \\
LLaVA-1.5/VAF & $.37451$ & $.32868$ & $.12165$ & $.10413$
& $+17.525$ & $+3.313$ & $0/5$ & $72.02$ & $68.75$ & $-3.27$ \\
Qwen/VGA & $.26610$ & $.26610$ & $.08019$ & $.08019$
& $0.000$ & $0.000$ & $5/5$ & $84.28$ & $84.26$ & $-0.02$ \\
Qwen/VAF & $.27883$ & $.26363$ & $.08461$ & $.07928$
& $+5.332$ & $+0.774$ & $0/5$ & $83.36$ & $82.28$ & $-1.08$ \\
\bottomrule
\end{tabular}
}
\caption{
AMBER discriminative split under compressed question-level Condition A and margin-preserving source-image-grouped Condition D. NLL-RIV and Brier-RIV are in units of $10^{-3}$; accuracy RIV, baseline and intervened accuracy, and $\Delta$ policy are in percentage points; absolute losses are reported directly. I-CI and T-CI denote image- and target-clustered $95\%$ confidence intervals, conditional on the cross-fitted predictions (Appendix~\ref{app:clustered_inference}). Baseline and intervened accuracies are first-token accuracies from the margins stored with the out-of-fold predictions, as in Figure~\ref{fig:acc_riv}. $\Delta$ policy is the executed intervention minus its own baseline and is a policy quantity; Acc.-RIV is $\operatorname{Acc}(q_1)-\operatorname{Acc}(q_0)$ for the audit predictors and is not. The two LLaVA-1.5 rows share a response-free predictor and therefore share $q_0$ losses, since $q_0$ never observes the intervention. Qwen/VGA selects the response-free identity candidate in all five outer folds, so $q_1\equiv q_0$, every paired difference is identically zero, and the interval is degenerate rather than infinitely precise. The two Qwen rows use different baseline runners (see text), so their absolute losses and absolute accuracies are not comparable with each other; each $\Delta$ and each RIV is computed within a single runner and is comparable across rows.
}
\label{tab:amber_full_results}
\end{table*}

Table~\ref{tab:amber_full_results} shows heterogeneous outcomes across backbone--intervention pairs. LLaVA-1.5/VGA, LLaVA-1.5/VAF, and Qwen/VAF retain positive Condition-D NLL-RIV, whereas Qwen/VGA selects the response-free identity candidate in all five outer folds.

For LLaVA-1.5/VAF and Qwen/VAF, positive incremental response value coexists with a negative raw policy accuracy change, and for LLaVA-1.5/VAF the two quantities are of nearly equal magnitude and opposite sign: the executed policy loses $3.27$ accuracy points relative to its baseline while the audited response is worth $+3.31$ accuracy points to a label predictor that already sees the baseline state. Operational utility and incremental value therefore differ in sign and not only in magnitude. We do not claim that the AMBER analysis establishes a universal cross-benchmark transfer pattern.

The Qwen rows use different baseline runners: Qwen/VGA runs through a compatibility wrapper around the VGA authors' Qwen runner (SDPA attention, the VGA prompt and generation path), whereas Qwen/VAF runs our own Qwen2.5-VL runner with the intervention disabled (eager attention, the HuggingFace chat template and processor, and a prompt serialization that includes image-pad tokens). Both use eight-token greedy generation, but the differing attention implementation and preprocessing yield different raw baseline accuracies. Because RIV and $\Delta$ are both computed within a pair against its own baseline, this does not affect either quantity; it means only that raw accuracies should not be compared across the two Qwen rows.

\subsection{AMBER Reference Sensitivity}
\label{app:amber_reference}

Table~\ref{tab:amber_reference} repeats the AMBER Condition-D
evaluation with the three references used on POPE: the full declared
reference, the reference without CLIP, and the baseline-only reference
of Appendix~\ref{app:reference_sensitivity}. All runs use one grouped
partition (seed $20260723$), which differs from the canonical partition
of Table~\ref{tab:amber_full_results}, so the full-reference column
differs slightly from that table.

\begin{table}[t]
\centering
{
\small
\setlength{\tabcolsep}{4pt}
\begin{tabular*}{\columnwidth}{@{\extracolsep{\fill}}llrc@{}}
\toprule
Pair & Reference & NLL-RIV & $95\%$ CI \\
\midrule
LLaVA-1.5/VGA & Full          & $+31.73$ & $[+27.65,+35.75]$ \\
              & No CLIP       & $+41.18$ & $[+36.39,+45.80]$ \\
              & Baseline-only & $+37.72$ & $[+32.33,+42.81]$ \\
\addlinespace
LLaVA-1.5/VAF & Full          & $+46.13$ & $[+40.41,+51.54]$ \\
              & No CLIP       & $+55.95$ & $[+50.39,+61.41]$ \\
              & Baseline-only & $+54.52$ & $[+48.63,+60.52]$ \\
\addlinespace
Qwen/VGA      & Full          & $0.00$   & $[0,0]$ \\
              & No CLIP       & $-0.32$  & $[-0.55,-0.08]$ \\
              & Baseline-only & $+0.31$  & $[-0.21,+0.85]$ \\
\addlinespace
Qwen/VAF      & Full          & $+16.02$ & $[+12.66,+19.50]$ \\
              & No CLIP       & $+21.14$ & $[+17.46,+24.68]$ \\
              & Baseline-only & $+20.21$ & $[+16.56,+23.97]$ \\
\bottomrule
\end{tabular*}
}
\caption{
AMBER Condition-D NLL-RIV under three references on one grouped
partition, in units of $10^{-3}$, with image-clustered $95\%$
conditional intervals.
}
\label{tab:amber_reference}
\end{table}

The three pairs with positive RIV keep intervals that exclude zero
under every reference, so the AMBER result does not depend on the CLIP
feature. Removing CLIP raises the estimate on both benchmarks, but the
largest POPE value under any reference is $+7.12$, against $+16$ to
$+56$ here. Qwen/VAF, whose vision encoder is not the CLIP model behind
$c_{\mathrm{CLIP}}$, follows the same pattern. The small negative
no-CLIP value for Qwen/VGA lies within the negative bias that the
procedure shows under a known null
(Table~\ref{tab:exact_null_results}).

\subsection{AMBER Predictor Families over Repeated Partitions}
\label{app:amber_family}

To provide variability over complete reruns rather than conditional
intervals alone, we repeat AMBER Condition D over ten grouped
partitions under each of the four predictor families of
Table~\ref{tab:predictor_grids}. Each partition regenerates the folds
and reruns foldwise preprocessing, selection, identity selection, and
outer refitting. Table~\ref{tab:amber_family} reports the results.

\begin{table*}[tbp]
\centering
{
\small
\setlength{\tabcolsep}{5pt}
\begin{tabular}{llrrrrcc}
\toprule
Pair & Family & Mean & SD & Min & Max & Positive & Identity folds \\
\midrule
LLaVA-1.5/VGA & Logistic        & $+38.06$ & $0.73$  & $+36.32$ & $+38.76$ & $10/10$ & $0/50$ \\
              & Spline-logistic & $+32.38$ & $0.59$  & $+31.06$ & $+33.01$ & $10/10$ & $0/50$ \\
              & MLP             & $+42.93$ & $12.52$ & $+27.55$ & $+59.53$ & $10/10$ & $1/50$ \\
              & XGBoost         & $+31.13$ & $1.55$  & $+28.36$ & $+32.94$ & $10/10$ & $0/50$ \\
\addlinespace
LLaVA-1.5/VAF & Logistic        & $+35.53$ & $0.50$  & $+34.70$ & $+36.32$ & $10/10$ & $0/50$ \\
              & Spline-logistic & $+33.54$ & $0.52$  & $+32.58$ & $+34.28$ & $10/10$ & $0/50$ \\
              & MLP             & $+45.87$ & $15.71$ & $+26.23$ & $+73.49$ & $10/10$ & $0/50$ \\
              & XGBoost         & $+47.05$ & $1.47$  & $+45.24$ & $+49.70$ & $10/10$ & $0/50$ \\
\addlinespace
Qwen/VAF      & Logistic        & $+12.86$ & $0.42$  & $+12.13$ & $+13.55$ & $10/10$ & $0/50$ \\
              & Spline-logistic & $+12.08$ & $0.42$  & $+11.46$ & $+12.74$ & $10/10$ & $0/50$ \\
              & MLP             & $+1.55$  & $5.86$  & $-6.61$  & $+14.02$ & $6/10$  & $33/50$ \\
              & XGBoost         & $+14.92$ & $0.37$  & $+14.16$ & $+15.33$ & $10/10$ & $0/50$ \\
\addlinespace
Qwen/VGA      & Logistic        & $-0.17$  & $0.14$  & $-0.41$  & $+0.08$  & $1/10$  & $25/50$ \\
              & Spline-logistic & $-0.01$  & $0.04$  & $-0.14$  & $0.00$   & $0/10$  & $49/50$ \\
              & MLP             & $+0.53$  & $1.88$  & $-0.52$  & $+5.85$  & $1/10$  & $48/50$ \\
              & XGBoost         & $-0.05$  & $0.16$  & $-0.51$  & $0.00$   & $0/10$  & $49/50$ \\
\bottomrule
\end{tabular}
}
\caption{
AMBER Condition-D NLL-RIV over ten grouped partitions for each
predictor family, in units of $10^{-3}$. Mean, SD, minimum, and maximum
are over partitions; Positive counts partitions with positive RIV;
Identity folds counts outer folds, five per partition, that select the
response-free identity candidate.
}
\label{tab:amber_family}
\end{table*}

Both LLaVA-1.5 pairs are positive in every partition under all four
families, with family means from $+31.13$ to $+47.05$. Qwen/VAF is
positive in every partition under logistic, spline-logistic, and
XGBoost predictors; the MLP is unstable for this pair, positive in six
of ten partitions with frequent identity selection. Qwen/VGA stays near
zero under every family and selects the identity in $50$--$98\%$ of
folds, so the procedure does not return positive values on AMBER by
construction. The MLP also has the largest partition-level spread for
the LLaVA-1.5 pairs, in line with its POPE behavior
(Table~\ref{tab:mlp_maxiter}).

\begin{table}[t]
\centering
{
\small
\setlength{\tabcolsep}{4pt}
\begin{tabular}{lrc}
\toprule
Pair & $\hat\alpha^{\mathrm{std}}$ & Image-clustered 95\% CI \\
\midrule
\multicolumn{3}{l}{\textit{POPE}} \\
LLaVA-1.5/VGA & $+0.0468$ & $[+0.0133,+0.0812]$ \\
LLaVA-1.5/VAF & $+0.0064$ & $[-0.0219,+0.0378]$ \\
LLaVA-NeXT/VGA & $-0.0031$ & $[-0.0414,+0.0343]$ \\
LLaVA-NeXT/VAF & $+0.0115$ & $[-0.0224,+0.0446]$ \\
Qwen/VGA & $+0.0204$ & $[-0.0199,+0.0597]$ \\
Qwen/VAF & $+0.0117$ & $[-0.0208,+0.0439]$ \\
\addlinespace
\multicolumn{3}{l}{\textit{AMBER}} \\
LLaVA-1.5/VGA & $+0.1823$ & $[+0.1644,+0.1993]$ \\
LLaVA-1.5/VAF & $-0.2109$ & $[-0.2287,-0.1938]$ \\
Qwen/VGA & $+0.0021$ & $[-0.0179,+0.0223]$ \\
Qwen/VAF & $-0.1407$ & $[-0.1600,-0.1217]$ \\
\bottomrule
\end{tabular}
}
\caption{
Standardized label alignment of the response residual, $\hat\alpha/\mathrm{SD}(e)$, with image-clustered 95\% confidence intervals computed on the same standardized scale. The residual is taken after fitting $\rho_I$ on the declared response-free reference out-of-fold under source-image grouping. Sign indicates the direction of the residual projection and not the sign of NLL-RIV. Magnitudes, not signed values, are the quantity compared across benchmarks.
}
\label{tab:alignment}
\end{table}

\subsection{Response Alignment Diagnostic}
\label{app:alignment}

We residualize $\rho_I$ on the declared response-free reference under source-image-grouped out-of-fold prediction and regress the residual on $(2Y-1)$, standardizing the slope by the residual standard deviation. Point estimates and intervals are standardized identically, as $\hat\alpha_b/\mathrm{SD}(e_b)$ within each of 2,000 image-cluster bootstrap replicates.

Table~\ref{tab:alignment} reports the ten evaluated pairs. The main text summarizes these as ``below 0.05'' for POPE against ``0.14--0.21'' for the three AMBER pairs with positive grouped RIV; both figures are magnitudes, and the AMBER signs are mixed, with two of the three negative. Sign indicates the direction of the residual projection and carries no implication for the sign of NLL-RIV, which is a log-loss reduction and is nonnegative in expectation for any usable alignment of either direction. For the executed policy, however, the sign matters: a response whose residual moves against the label lowers accuracy when the policy follows it. This is consistent with the two negative AMBER pairs, LLaVA-1.5/VAF and Qwen/VAF, being the two whose accuracy falls while their RIV is positive, and with LLaVA-1.5/VGA, the positive pair, raising accuracy (Table~\ref{tab:acc_riv_data}).

The POPE and AMBER intervals do not overlap: the largest POPE endpoint in magnitude is $0.081$ against a smallest AMBER endpoint of $0.122$ among the three pairs with positive grouped RIV, so the separation is not an artifact of the point estimates alone. AMBER Qwen/VGA is the exception in the expected direction: its interval includes zero, which is consistent with the degenerate response channel implied by identity selection in all five outer folds rather than with a detected alignment that the predictor failed to use.

\end{document}